# Multi-physics-informed neural networks enable reliable hydrogen-flow prediction in proton exchange membrane water electrolysis

Mohammad Abdul Baseer[1,2], Alex Álisson Bandeira Santos[4], Prashant Kumar[1,2,3], [*]Erick Giovani Sperandio Nascimento[1,2,3,4]

[1]Surrey Institute for People-Centred Artificial Intelligence, Faculty of Engineering and Physical Sciences, University of Surrey, Guildford, GU27XH, United Kingdom. ma04676@surrey.ac.uk, erick.sperandio@surrey.ac.uk

[2]Global Centre for Clean Air Research (GCARE), School of Engineering, Civil and Environmental Engineering and Physical Sciences, University of Surrey, Guildford, GU2 7XH, United Kingdom. p.kumar@surrey.ac.uk

[3]Institute for Sustainability, University of Surrey, Guildford, GU2 7XH, United Kingdom. p.kumar@surrey.ac.uk

[4]Stricto Sensu Department, SENAI CIMATEC University, Salvador, Bahia, Brazil. alex.santos@fieb.org.br, erick.sperandio@fieb.org.br

## Abstract

Green hydrogen ($GH_2$) production through proton exchange membrane water electrolysis (PEMWE) is increasingly important for low-carbon energy systems, yet accurate and trustworthy prediction of hydrogen ($H_2$) output remains challenging across diverse operating and cell-configuration settings. Conventional data-driven neural networks can learn nonlinear relationships from experimental data, but they do not explicitly account for the electrochemical principles that govern $H_2$ generation. Here we develop a multi-physics-informed neural-network (Multi-PINN) framework for $H_2$-flow prediction using an experimentally derived PEMWE dataset. The framework incorporates two physics-guided targets during training: $H_2$ production estimated from direct current using Faraday’s law and $H_2$ production estimated from current density and electrode area. The approach is implemented using multilayer perceptron (MLP) and one-dimensional convolutional neural-network (1DCNN) architectures within the proposed Multi-PINN formulation. Model reliability was evaluated using an independent test set, 5-fold cross-validation, residual and error-distribution analysis, non-parametric statistical testing, bootstrap 95% confidence intervals, inference-time assessment and SHapley Additive exPlanations (SHAP). The 1DCNN-Multi-PINN achieved stronger overall regression performance, with an $R^2$ of 0.99751, MSE of 1152.678, NMSE of 0.00248 and Pearson correlation of 0.99876, while the MLP-Multi-PINN achieved the lower MAE of 8.29369. Five-fold cross-validation further demonstrated stable predictive behaviour across different training-validation partitions. Both models retained millisecond-scale single-sample inference, while SHAP analysis identified power, power density, cell voltage, current and current density as the dominant predictors, supporting the physical relevance of the learned relationships. These findings demonstrate that multi-physics-informed learning can combine predictive accuracy, statistical robustness, physical interpretability and computational efficiency for future renewable-integrated PEMWE applications.

## 1. Introduction

$GH_2$ is increasingly viewed as an important energy carrier for decarbonising sectors that are difficult to electrify directly, including heavy industry, chemical production, transport and long-duration energy storage. Among different $H_2$-production routes, water electrolysis is expected to play an increasing role in future low-carbon $H_2$ pathways, as shown in Figure 1(a). Within electrolytic $H_2$ technologies, PEMWE is particularly attractive because it can operate at high current density, respond rapidly to fluctuating power input and integrate with renewable electricity. These characteristics make PEMWE suitable for future energy systems in which $H_2$ production is coupled with variable wind and solar generation. The relevance of PEMWE is further supported by projected reductions in PEM electrolysis costs. As shown in Figure 1(b), PEM electrolysis cost is expected to decrease from 112 £/MWh $H_2$ (higher heating value, HHV) in 2025 to 79 £/MWh $H_2$ (HHV) in 2035 and 71 £/MWh $H_2$ (HHV) in 2050, with electricity cost remaining the dominant cost component. This projected cost reduction highlights the increasing importance of PEMWE as a scalable electrolysis technology. However, wider deployment of PEMWE requires reliable digital tools that can predict $H_2$ output under diverse operating and cell-configuration settings. Accurate $H_2$-flow prediction is important for PEMWE design, monitoring, optimisation and control. In practical systems, $H_2$ output is not determined by one variable alone, but by the combined influence of electrochemical current, cell voltage, current density, electrode area, water-flow rate, temperature, pressure, catalyst materials, membrane properties and cell configuration. This creates a modelling challenge, especially when available data are collected from heterogeneous experimental studies rather than from a single controlled electrolyser setup. Therefore, the trends shown in Figure 1 motivate the need for physically informed prediction models that can support reliable $H_2$-flow estimation in PEMWE systems.

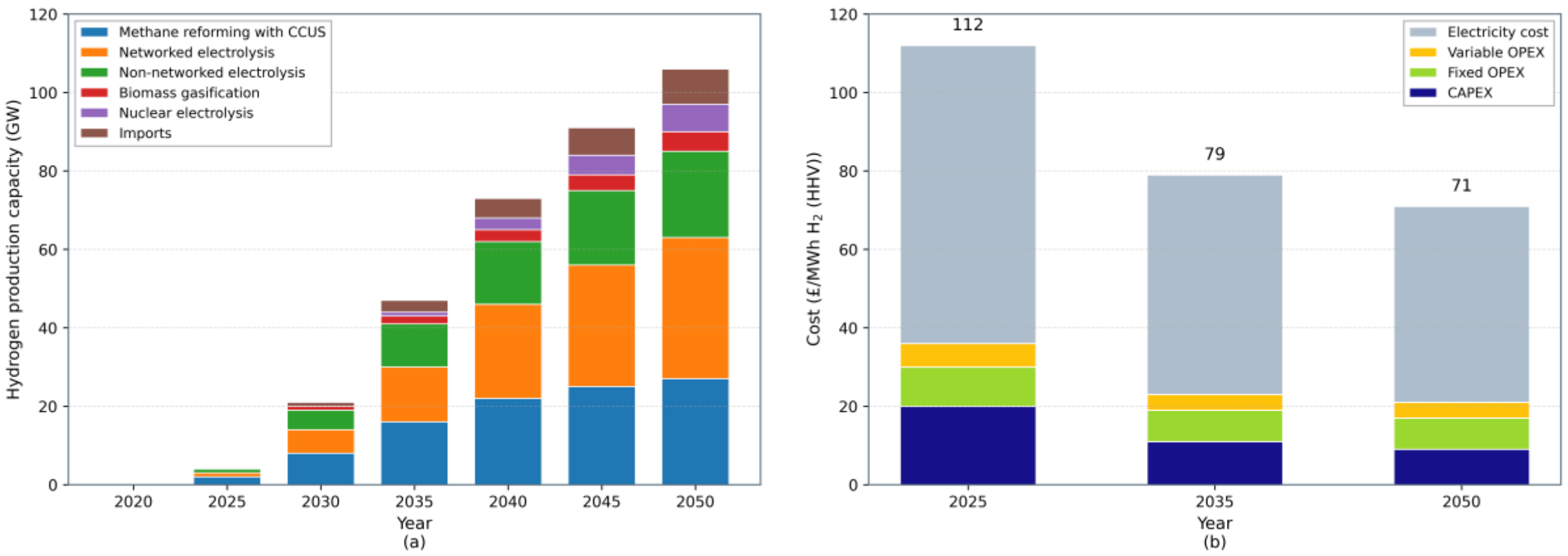

Figure 1. (a) Projected $H_2$-production capacity by technology. (b) Projected PEM electrolysis cost components. Source: Adapted from Hydrogen UK (2023), based on BEIS (2021) cost estimates assuming dedicated offshore wind as the electricity source.

Machine learning (ML) provides a practical route for modelling PEMWE $H_2$ production because it can learn nonlinear relationships directly from experimental data. Neural-network models can map operating and cell-configuration descriptors to $H_2$-flow output without requiring a fully resolved electrochemical model. This is useful for datasets containing different membranes, catalysts, electrode areas, cell designs and operating ranges. However, purely data-driven models may depend mainly on statistical correlations in the training data. Even when they achieve high accuracy, their predictions may be difficult to interpret physically, which can reduce confidence when such models are used for engineering analysis or operational decision-making. Physics-informed ML addresses this limitation by embedding scientific relationships into the learning process. In water electrolysis, Faraday’s law provides a direct link between electric current and $H_2$ generation, while the current-density/electrode-area relation gives an additional representation of electrochemical current through the active area. These relationships are directly relevant to PEMWE because $H_2$ production is fundamentally governed by charge transfer. Nevertheless, many ML-based $H_2$-prediction studies remain mainly empirical, and limited work has incorporated both Faraday-law $H_2$-production and current-density/electrode-area consistency into neural-network training for PEMWE $H_2$-flow prediction. This study builds on our earlier AI-driven surrogate modelling work for PEMWE $H_2$-production, which demonstrated the value of data-driven ML/DL models for accurate $H_2$- flow prediction (Baseer et al., 2025). The present work extends that direction by embedding electrochemical physics into neural-network training, moving from purely data-driven surrogate modelling towards physics-informed and explainable $H_2$-flow prediction.

To address this gap, this study proposes a Multi-PINN framework for reliable $H_2$-flow prediction in PEMWE. The framework uses experimentally derived PEMWE data and incorporates two physics-guided $H_2$-production targets during training. The first target is calculated from direct cell current using Faraday’s law, while the second is calculated from current density and electrode area before applying the Faraday relation. These targets are included in the training loss so that the model learns from both experimental measurements and electrochemical production behaviour. The proposed framework is implemented using MLP and 1DCNN architectures. Both proposed Multi-PINN models are evaluated using the same preprocessing, train-validation-test split and evaluation pipeline, enabling a consistent comparison of their predictive performance, robustness, computational efficiency and explainability. Model performance is assessed using predictive accuracy metrics, residual and error-distribution analysis, statistical tests, bootstrap confidence intervals (CIs), single-sample inference timing and SHAP-based explainability. This evaluation design allows the study to examine not only prediction accuracy, but also robustness, computational practicality and physical consistency of the learned relationships.

Accordingly, the objectives of this study are to: (1) develop a Multi-physics-informed neural-network framework for PEMWE $H_2$-flow prediction; (2) embed Faraday-law $H_2$-production behaviour and current-density/electrode-area consistency into the training loss; (3) compare the proposed Multi-PINN models under identical evaluation settings; (4) assess predictive accuracy, robustness, residual behaviour and single-sample inference cost; and (5) use SHAP analysis to interpret whether the learned feature contributions are physically consistent with PEMWE $H_2$-production behaviour. The following section reviews related work on PEMWE modelling, ML-based $H_2$ prediction and physics-informed learning for energy-system applications.

# 2. Literature Review

## 2.1 PEMWE and hydrogen-flow modelling

PEMWE has become an important technology for low-carbon $H_2$-production because it combines high current-density operation, compact system design, high $H_2$ purity and rapid dynamic response under variable power input. Wang et al. (2022) reviewed PEMWE fundamentals and highlighted its advantages for high-purity $H_2$-production, renewable-energy compatibility, high current density and compact system characteristics. PEMWE is also well suited to renewable-electricity integration because low-temperature electrolysers can respond to variable power input from photovoltaic and other renewable sources. Martinez et al. (2023) reviewed the dynamic operation of water electrolysers for photovoltaic-system integration and discussed the importance of electrolyser response under fluctuating renewable power. More broadly, water electrolysis is recognised as an important route for energy storage, grid balancing and sector coupling in future sustainable energy systems. Buttler and Spliethoff (2018) showed that electrolysis can support power-to-gas and power-to-liquids pathways by linking electricity, mobility, heating and chemical sectors.

$H_2$-flow prediction in PEMWE remains challenging because electrolyser output is affected by interacting electrochemical, thermal, material and operating parameters. Variables such as current, voltage, current density, active area, temperature, pressure, membrane properties, catalyst materials and cell design can influence PEMWE behaviour, making modelling difficult when datasets combine heterogeneous experimental conditions. Kumar and Lim (2023) reviewed recent advances in PEMWE and discussed the influence of materials, operating conditions and cell components on $H_2$-production performance. Traditional PEMWE modelling approaches, including electrochemical equations, polarisation-curve models and system-level performance models, are useful for understanding electrolyser behaviour. However, these approaches often require detailed physical parameters or controlled experimental conditions, which can limit their direct application to heterogeneous experimental datasets. Faraday’s law provides the fundamental electrochemical relationship between electric current and $H_2$-production in water electrolysis. Because $H_2$ generation is governed by charge transfer, current is directly linked to the theoretical $H_2$-production rate. Buttler and Spliethoff (2018) described the electrochemical splitting of water and the role of electrical energy in $H_2$ generation. In addition to direct current, the relation between current density and electrode area provides a physically meaningful way to estimate effective electrochemical current through the active area. This relationship is important because PEMWE performance is commonly analysed through voltage-current-density behaviour and operating-area effects. Wang et al. (2022) highlighted current density as a central operating variable in PEMWE performance analysis.

## 2.2 ML for PEMWE hydrogen-production prediction

ML has become an important approach for modelling PEMWE $H_2$-production because it can learn nonlinear relationships between operating parameters and output performance directly from experimental data. Ozdemir and Pektezel (2024) used support vector machine, MLP and random forest models to predict current density and $H_2$-flow rate in an experimental PEM electrolyser, showing that ML can support performance prediction from measured PEMWE operating data. Recent studies have also used ML to analyse how operating variables affect $H_2$-production in PEMWE. Shomope et al. (2025) developed a data-driven framework for PEMWE and showed that models such as random forest, support vector machine and XGBoost can predict $H_2$-production rates while providing insight into key operating parameters such as cell voltage and current. Neural-network and surrogate-modelling approaches are useful when PEMWE datasets contain many electrochemical, cell-configuration and operating variables. In our earlier work, Baseer et al. (2025) developed an AI-driven surrogate model for simulating $H_2$-production via PEMWE using several ML and deep-learning models, including gradient boosting, convolutional neural networks, long short-term memory networks and MLPs. Their study also applied SHAP analysis to improve model interpretability and transparency.

ML has also been applied to commercial PEMWE operating data to investigate the influence of operating temperature, current density, catalyst loading and transport-layer properties. Hayatzadeh et al. (2024) used ML algorithms for operating-parameter prediction in PEMWEs and showed that genetic-algorithm-optimised support vector regression can achieve prediction accuracy comparable to artificial neural networks. These studies demonstrate that ML can provide accurate and flexible prediction models for PEMWE performance and $H_2$-production. However, most existing approaches remain primarily data-driven, meaning that their predictions are mainly constrained by statistical patterns in the training data rather than by electrochemical $H_2$-production principles. Therefore, there is a need for models that combine the predictive flexibility of ML with physically meaningful constraints such as Faraday-law $H_2$-production and current-density/electrode-area consistency.

## 2.3 Physics-informed learning for electrochemical and energy systems

Physics-informed ML provides a way to combine data-driven learning with known physical relationships. Instead of training a neural network only to minimise prediction error, physics-informed models include additional constraints or loss terms so that predictions remain closer to the governing behaviour of the system. Raissi et al. (2019) introduced PINNs as a deep-learning framework for solving forward and inverse problems by embedding physical laws into neural-network training. Physics-informed learning has since been applied across scientific and engineering problems where purely data-driven models may be limited by data scarcity, noise or weak physical consistency. Karniadakis et al. (2021) reviewed physics-informed ML and showed that embedding physics into ML can support forward modelling, inverse problems, hidden-physics discovery and high-dimensional scientific applications.

In renewable-energy systems, physics-informed ML is increasingly used to improve the reliability and interpretability of ML models by combining measured data with domain knowledge. Parsa (2025) reviewed physics-informed ML for renewable-energy systems and highlighted its role in improving model accuracy, reliability and interpretability by incorporating physical laws into ML frameworks. Physics-informed learning is also relevant for electrochemical energy devices because their behaviour is governed by charge transfer, transport processes, conservation relationships and thermodynamic effects. Recent work on knowledge-integrated ML for electrochemical energy devices has emphasised that electrochemical systems share fundamental physical processes across cell-configuration and architectures, making physics-guided modelling useful for improving reliability and generalisation. For water electrolysis, Faraday’s law provides a direct physical connection between electrical current and $H_2$ generation. Therefore, this relationship can be used as a physics-guided constraint when developing $H_2$-production prediction models. In alkaline water electrolysis, Yan et al. (2026) developed a transfer-learning-enhanced deep neural-network surrogate model for rapid multiphysics simulation and used physics-related relationships, including Faraday-law-based $H_2$-production behaviour, to support electrolyser modelling.

Physics-informed approaches have also started to appear specifically in PEMWE studies. Kim et al. (2026) developed a hard-constraint physics-residual network for $H_2$ crossover prediction and high-pressure extrapolation in PEMWE, comparing the proposed method with a purely data-driven neural network and a soft-constraint PINN. Their work shows that physics-guided constraints can be useful for improving reliability in PEMWE prediction tasks. However, existing physics-informed studies for water electrolysis often focus on $H_2$ crossover, spatial-field prediction, voltage behaviour, degradation forecasting or simulation-based surrogate modelling (Lu et al., 2026). Direct PEMWE $H_2$-flow prediction from heterogeneous tabular experimental data using both Faraday-law current-based $H_2$-production and current-density/electrode-area consistency remains less explored. This gap motivates the Multi-PINN framework developed in the present study.

## 2.4 Research gap and contribution

While previous studies have made considerable progress in PEMWE modelling, ML-based $H_2$-production prediction and physics-informed learning, several important gaps remain. Existing studies have investigated PEMWE process modelling, operating-parameter prediction, $H_2$-flow estimation, surrogate modelling and explainable ML for electrochemical systems. In our earlier work, Baseer et al. (2025) developed an AI-driven surrogate-modelling framework for PEMWE $H_2$-production prediction using real-world datasets from multiple sources and a broad comparison of ML and DL models. Although that study demonstrated strong predictive performance and model interpretability, it remained primarily data-driven and did not embed electrochemical $H_2$-production constraints directly into neural-network training. Therefore, there is still a need for a physically informed prediction framework that can combine measured

PEMWE data with Faraday-law $H_2$-production behaviour and current-density/electrode-area consistency.

The key gaps identified from the literature are summarised as follows: (1) Existing PEMWE prediction studies commonly focus on data-driven ML or DL models, while the direct integration of electrochemical $H_2$-production constraints into neural-network training remains limited. (2) Previous AI-driven surrogate modelling for PEMWE H2-production has shown strong predictive accuracy, but the learning process remains mainly empirical when Faraday-law behaviour is not embedded into the training objective. (3) Faraday’s law provides a fundamental relationship between electric current and $H_2$ generation, but its use as a physics-guided target for PEMWE $H_2$-flow prediction is still less explored. (4) Current density and electrode area provide a physically meaningful representation of effective electrochemical current, but this relation is rarely combined with Faraday-law $H_2$-production in a unified neural-network loss function. (5) Many ML-based PEMWE studies focus mainly on prediction accuracy, while fewer studies jointly assess residual behaviour, statistical robustness, bootstrap confidence intervals, inference cost and explainability. (6) Explainability methods such as SHAP can help interpret model behaviour, but further evaluation is needed to examine whether the dominant learned features are consistent with PEMWE electrochemical $H_2$-production behaviour.

To address these gaps, this study develops a Multi-PINN framework for reliable $H_2$-flow prediction in PEMWE. The main contributions of this study are summarised as follows: (1) This study extends previous data-driven PEMWE surrogate modelling by embedding electrochemical physics directly into neural-network training. (2) Two physics-guided $H_2$-production targets are incorporated into neural-network training: one calculated from direct cell current using Faraday’s law and another calculated from current density and electrode area before applying the Faraday relation. (3) Physics-informed MLP and 1DCNN models are developed and evaluated under identical preprocessing, train-validation-test split and evaluation settings to enable a consistent comparison between the two proposed Multi-PINN architectures. (4) The proposed framework is evaluated using predictive accuracy metrics, residual and error-distribution analysis, statistical tests, bootstrap confidence intervals and single-sample inference-time measurement. (5) SHAP analysis is used to interpret the trained models and examine whether the most influential features are physically consistent with PEMWE $H_2$-production behaviour.

Finally, this study contributes a physically informed and explainable AI framework for PEMWE $H_2$-flow prediction. By extending data-driven surrogate modelling with Faraday-law $H_2$-production behaviour, current-density/electrode-area consistency and SHAP-based interpretation, the proposed framework provides a practical basis for accurate, reliable and computationally efficient digital modelling of renewable-integrated PEM water electrolysis systems.

## 3. Methodology

This section presents the proposed Multi-PINN framework for $H_2$-flow prediction in proton exchange membrane water electrolysis. The framework builds on data-driven PEMWE surrogate modelling by embedding electrochemical $H_2$-production relationships directly into neural-network training. The main objective is to improve the physical reliability and interpretability of $H_2$-flow prediction while maintaining high predictive accuracy and low inference cost. Unlike purely data-driven models that minimise only the difference between measured and predicted $H_2$-flow rates, the proposed framework includes additional physics-guided loss terms. These terms are derived from Faraday-law $H_2$-production and the current-density/electrode-area relation. Therefore, the model learns not only from experimental $H_2$-flow measurements, but also from electrochemical behaviour that governs $H_2$ generation. The methodology consists of five main stages: dataset preparation, preprocessing, physics-guided target calculation, Multi-PINN model training, and model evaluation. The evaluation includes predictive accuracy, residual behaviour, statistical robustness, bootstrap CIs, single-sample inference-time measurement and SHAP-based explainability. The same dataset split, preprocessing pipeline and evaluation procedure are applied to all models to ensure a fair comparison between the physics-informed MLP and 1DCNN architectures.

## 3.1 Dataset description and preprocessing

The dataset used in this study was compiled from publicly available supplementary data reported in previous PEMWE studies, mainly Mohamed et al. (2022) and Rui et al. (2023). After cleaning and harmonising the data sources, the final dataset contained 1,210 PEMWE operating data points with 27 columns. Of these, 26 columns were used as input features, while $H_2$-flow rate was used as the target variable. Each data point represents one PEMWE operating condition with electrochemical, material and system-level descriptors, together with the measured $H_2$-flow-rate response.

Table 1. Summary of PEMWE dataset variables used in this study

| **Category** | **Variables/description** |
| --- | --- |
| Electrochemical variables | Cell voltage, cell current, current density, power, power density |
| Design variables | Electrode area, anode flow area, cathode flow area, cell design type, cell design number, electrode shape |
| Material variables | Membrane type, anode/cathode type, anode/cathode catalyst, anode/cathode gas diffusion electrode |
| Operating variables | Water-flow rate, temperature, pressure, catholyte, anolyte, flow type A, flow type C |

The input variables include cell voltage, cell current, current density, electrode area, water-flow rate, temperature, pressure, power, power density, membrane type, catalyst type, electrode materials, gas diffusion electrode information, cell design and flow-field descriptors. These variables allow the models to learn from both operating conditions and material/design characteristics that influence PEMWE $H_2$-production. Before model development, the dataset was cleaned and prepared for neural-network training. Numerical variables were processed using imputation and scaling, while categorical variables such as membrane type, catalyst type, anode/cathode type, gas diffusion electrode and cell design were encoded into numerical form. The processed feature matrix was then used as the common input for the Multi-PINN models. For the present Multi-PINN study, the dataset was divided into training, validation and testing subsets using a 60:10:30 split. This resulted in 725 training samples, 122 validation samples and 363 testing samples. Table 1 summarises the main dataset characteristics and the PEMWE variable groups used for model development.

## 3.2 Proposed Multi-PINN modelling framework

The proposed Multi-PINN framework is designed to predict $H_2$-flow rate from PEMWE operating, electrochemical, material and design variables while embedding electrochemical knowledge into the training process. The model receives the processed input feature and learns to estimate the measured $H_2$-flow-rate response. The framework introduces physics-guided loss terms based on $H_2$-production behaviour. The framework uses two neural-network architectures: an MLP-Multi-PINN and a 1DCNN-Multi-PINN. The MLP architecture learns nonlinear relationships among the tabular PEMWE input variables through fully connected layers. The 1DCNN architecture captures local feature interactions among the ordered input variables through convolutional filters before producing the final regression output. Unlike purely data-driven neural networks, where training is guided only by the difference between predicted and measured $H_2$-flow rate, the proposed Multi-PINN is trained using both experimental and physics-guided information. The experimental component minimises the error between predicted and measured $H_2$-flowrate. The physics-informed components minimise the difference between the predicted $H_2$-flowrate and two physics-guided $H_2$-production targets. The first target is calculated using direct cell current through Faraday’s law, while the second target is calculated using the current-density/electrode-area relation before applying the Faraday relation. This design allows the neural network to learn from measured PEMWE data while being softly guided towards electrochemically meaningful $H_2$-production behaviour. The physics constraints are applied only during training through the loss function. During inference, the trained model predicts $H_2$-flow rate directly from the input features without requiring additional physics-loss calculations. This keeps the prediction stage computationally efficient while retaining the benefit of physics-informed training.

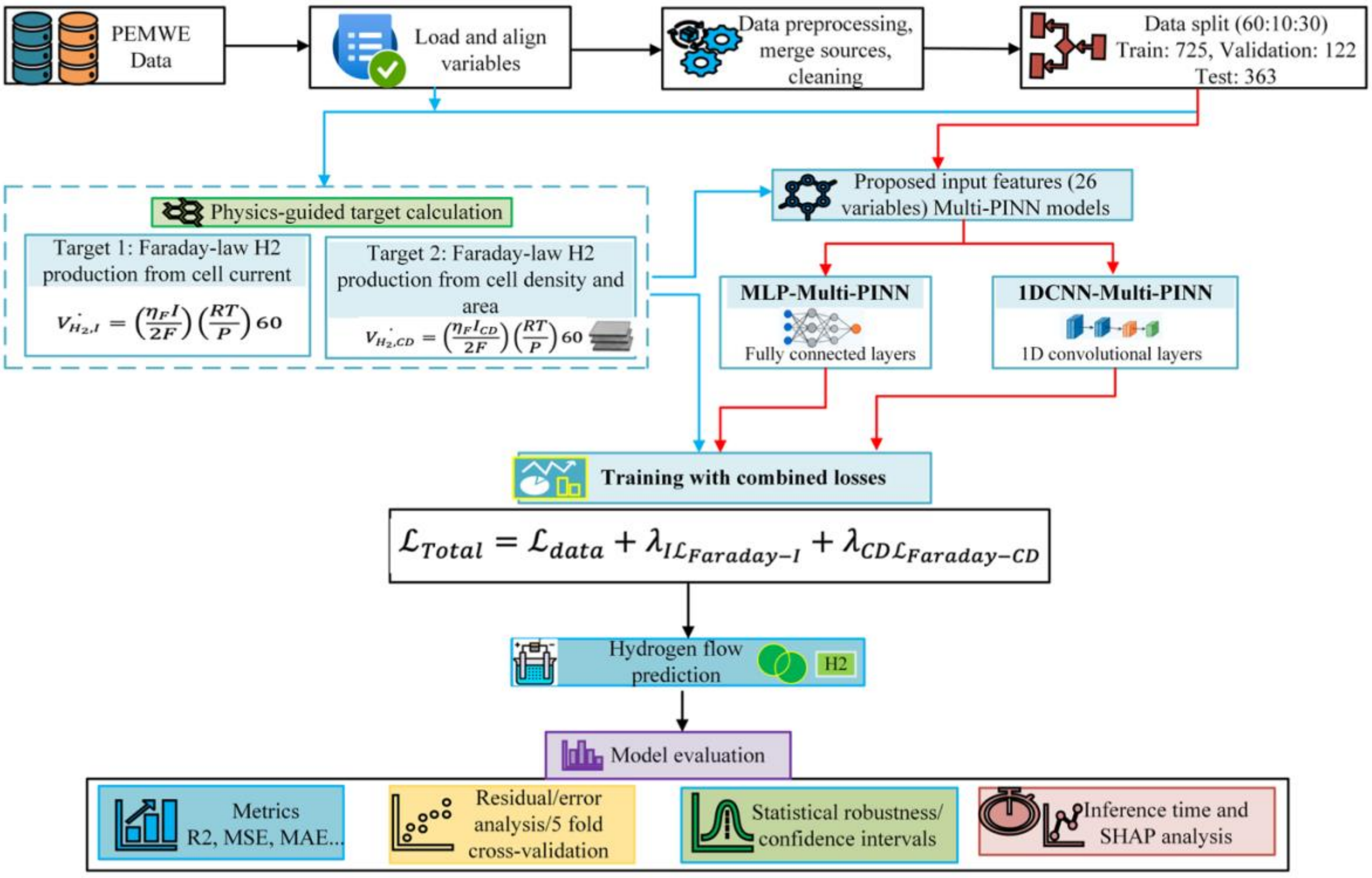

Figure 2. Proposed Multi-PINN framework for PEMWE $H_2$-flow prediction.

Figure 2 illustrates the proposed Multi-PINN framework for PEMWE $H_2$-flow prediction. The workflow starts with dataset preparation and preprocessing, followed by calculation of the Faraday-current and current-density/electrode-area-derived $H_2$-production targets. The processed features are then passed to the MLP and 1DCNN Multi-PINN models. During training, the total loss combines the data loss and the two physics-guided loss terms. The trained models are finally evaluated using predictive accuracy, residual analysis, statistical testing, bootstrap CIs, inference-time measurement and SHAP-based explainability.

## 3.3 Physics-guided hydrogen-production targets

The proposed Multi-PINN framework incorporates electrochemical $H_2$-production behaviour through two physics-guided targets. These targets are calculated from the input variables and used only during model training. The first target is based on direct cell current, while the second target is based on the current-density/electrode-area relation. Both targets are derived from Faraday’s law, which links electric charge transfer to $H_2$-generation in water electrolysis. For the first physics-guided target, the theoretical molar $H_2$-production rate is calculated from the measured cell current. According to Faraday’s law, two electrons are required to produce one molecule of $H_2$. Following the Faraday-law formulation used by Yodwong et al. (2020), the molar $H_2$-production rate from direct current is expressed as:

$$\dot{n_{H_2,I}} = \frac{\eta_F I}{2F} \tag{1}$$

where $\dot{n_{H_2,I}}$ is the molar $H_2$-production rate calculated from direct current, $I$ is the measured cell current, $\eta_F$ is the Faradaic efficiency, and $F$ is Faraday’s constant.

To express $H_2$-production in volumetric flow-rate form, the molar $H_2$-production rate is converted using the ideal-gas relation. Following the Faraday-law and general gas-equation formulation used by Gómez et al. (2020), the $H_2$-flow-rate target calculated from direct current is given by:

$$\dot{V_{H_2,I}} = \left(\frac{\eta_F I}{2F}\right)\left(\frac{RT}{P}\right)60 \tag{2}$$

where $\dot{V_{H_2,I}}$ is the $H_2$-flow-rate target calculated from direct current, $R$ is the ideal-gas constant, $T$ is the cell temperature, $P$ is the operating pressure, and the factor 60 converts the flow rate from seconds to minutes. In this study, (R = 82.057 mL-atm/mol/K), (F = 96485 C /mol), temperature is expressed in K, pressure is expressed in atm, and $H_2$-flow rate is expressed in mL/min.

The second physics-guided target is calculated using the current-density/electrode-area relation. Current density represents the electric current per unit electrode area (Järvinen et al., 2022). Therefore, the effective electrochemical current can be estimated as:

$$I_{CD} = j \times A \tag{3}$$

where $I_{CD}$ is the current estimated from current density and electrode area, $j$ is the current density and expressed in A $cm^{-2}$, and $A$ is the electrode area is expressed in $cm^2$.

The current-density/electrode-area-derived current is then substituted into the Faraday-law expression in Eq. (1) to calculate the second molar $H_2$-production target:

$$\dot{n_{H_2,CD}} = \frac{\eta_F I_{CD}}{2F} \tag{4}$$

The corresponding $H_2$-flow-rate target is obtained by substituting the current-density/electrode-area-derived current into the volumetric Faraday-law expression in Eq. (2):

$$\dot{V_{H_2,CD}} = \left(\frac{\eta_F I_{CD}}{2F}\right)\left(\frac{RT}{P}\right)60 \tag{5}$$

where $\dot{V_{H_2,CD}}$ is the $H_2$-flow-rate target calculated from the current-density/electrode-area-derived current. This second target provides an additional physics-informed constraint because it links $H_2$-production to the active-area representation of electrochemical current. Both physics-guided targets are expressed in the same unit as the measured $H_2$-flow-rate output. These targets are not used as replacement labels; instead, they are used as soft physical guidance terms in the Multi-PINN loss function. Therefore, the model learns from the measured PEMWE $H_2$-flow data while being guided towards electrochemically meaningful $H_2$-production behaviour.

## 3.4 Multi-PINN loss formulation

The proposed Multi-PINN models are trained using a combined loss function that includes both data-driven and physics-guided components. The data-driven component measures the difference between the predicted $H_2$-flow rate and the experimentally measured $H_2$-flow rate. The physics-guided components measure the difference between the predicted $H_2$-flow rate and the two $H_2$-flow-rate targets defined in Section 3.3. The data loss is defined as:

$$\mathcal{L}_{data} = \frac{1}{N}\sum_{i=1}^{N}\left(H_{2,i}^{true} - H_{2,i}^{pred}\right)^2 \tag{6}$$

where $\mathcal{L}_{data}$ is the data-driven loss, $N$ is the number of training samples, $H_{2,i}^{pred}$ is the predicted $H_2$-flow rate, and $H_{2,i}^{true}$ is the measured $H_2$-flow rate for sample $i$. The first physics-guided loss penalises the difference between the predicted $H_2$-flow rate and the Faraday-current $H_2$-flow-rate target calculated from direct cell current:

$$\mathcal{L}_{Faraday-I} = \frac{1}{N}\sum_{i=1}^{N}\left(H_{2,i}^{Faraday-I} - H_{2,i}^{pred}\right)^2 \tag{7}$$

where $\mathcal{L}_{Faraday-I}$ is the physics loss calculated using the Faraday-law $H_2$-flow target from direct cell current, and $H_{2,i}^{Faraday-I}$ is the Faraday-current $H_2$-flow target for sample $i$.

The second physics-guided loss penalises the difference between the predicted $H_2$-flow rate and the $H_2$-flow-rate target calculated from the current-density/electrode-area-derived current:

$$\mathcal{L}_{Faraday-CD} = \frac{1}{N}\sum_{i=1}^{N}\left(H_{2,i}^{Faraday-CD} - H_{2,i}^{pred}\right)^2 \tag{8}$$

where $\mathcal{L}_{Faraday-CD}$ is the current-density/electrode-area physics loss, and $H_{2,i}^{Faraday-CD}$ is the $H_2$-flow-rate target calculated from the current-density/electrode-area-derived current for sample $i$.

The total Multi-PINN loss is then formulated as:

$$\mathcal{L}_{Total} = \mathcal{L}_{data} + \lambda_{I\mathcal{L}_{Faraday-I}} + \lambda_{CD\mathcal{L}_{Faraday-CD}} \tag{9}$$

where $\mathcal{L}_{Total}$ is the total Multi-PINN training loss, $\lambda_I$ is the loss weight for the *Faraday-I* physics loss, and $\lambda_{CD}$ is the loss weight for the *Faraday-CD* physics loss. In this study, both physics-loss weights were set to 0.0001. This formulation allows the model to prioritise agreement with the measured $H_2$-flow data while also being softly guided by electrochemical $H_2$-production behaviour. The physics-guided terms are used only during model training. During inference, the trained model predicts $H_2$-flow rate directly from the processed input features without calculating the physics losses.

## 3.5 Multi-PINN model architectures

This section presents the architectures of the two neural-network models implemented within the proposed Multi-PINN framework. Although both models use the same processed PEMWE input variables and the same combined physics-guided loss formulation defined in Eq. (9), they differ in how the input features are represented and processed.

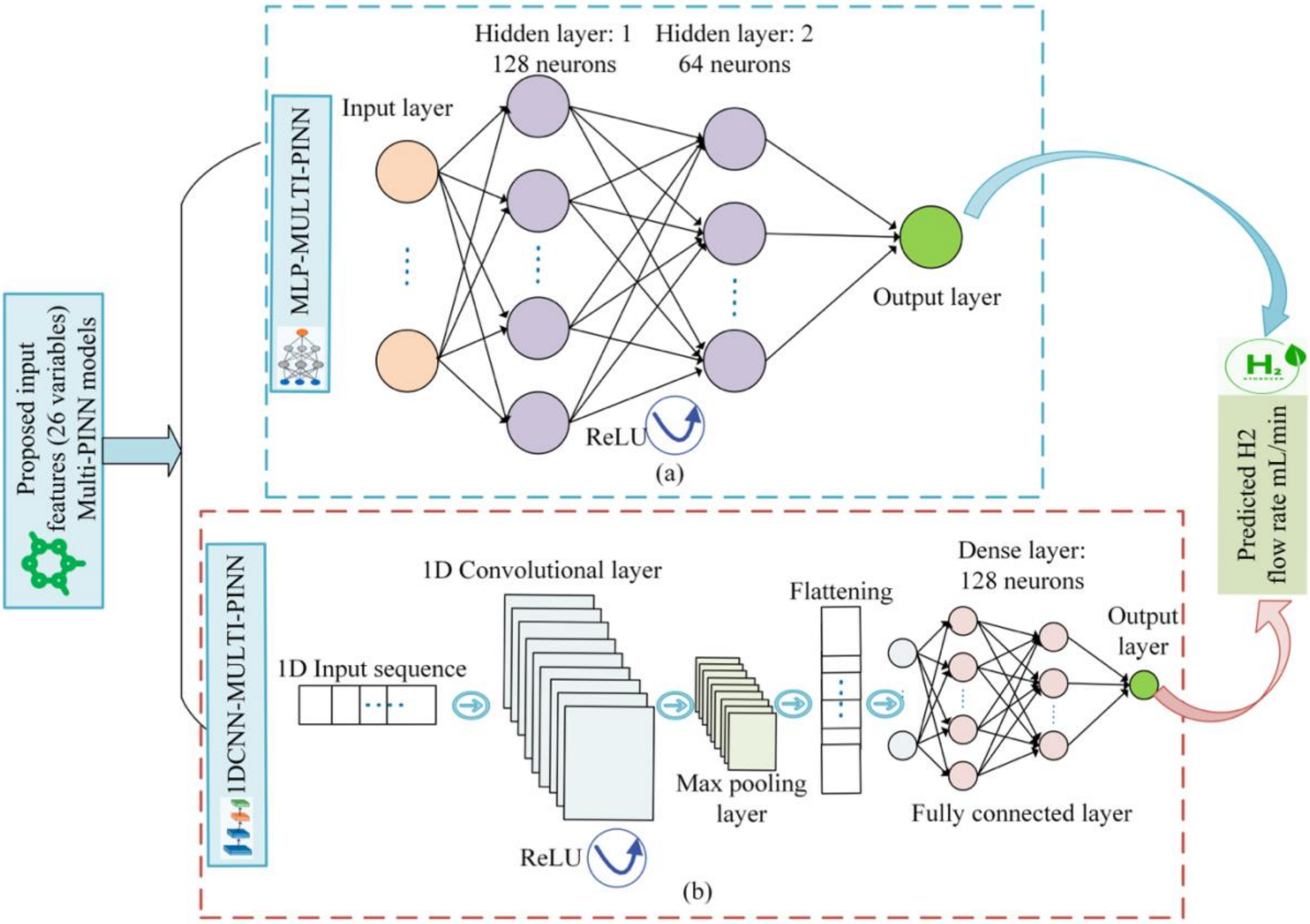

Figure 3 (a, b). Multi-PINN training framework for PEMWE $H_2$-flow prediction using MLP and 1DCNN backbones.

Figure 3(a) shows the MLP-Multi-PINN architecture, while Figure 3(b) shows the 1DCNN-Multi-PINN architecture. Both models produce a single output corresponding to the predicted $H_2$-flow rate. As shown in Figure 3(a)**,** the MLP-Multi-PINN uses a feedforward fully connected architecture. The processed PEMWE feature is passed through two hidden layers containing 128 and 64 neurons, respectively. ReLU activation is applied to both hidden layers to capture nonlinear relationships among the electrochemical, operating, material and design variables. The final layer consists of a single neuron with linear activation, which provides the predicted $H_2$-flow rate. Figure 3(b) shows the 1DCNN-Multi-PINN architecture. The processed feature is first reshaped into a 1D sequence so that convolution can be applied along the feature dimension. A 1D convolutional layer containing 64 filters with a kernel size of 3 and ReLU activation is used to extract local interactions among neighbouring input features. This is followed by a 1D max-pooling layer with a pool size of 2, which reduces the dimensionality of the convolutional feature maps while retaining the strongest local responses. The pooled feature maps are then flattened and passed through a fully connected layer containing 128 neurons with ReLU activation. Finally, a single neuron with linear activation produces the predicted $H_2$-flow rate.

## 3.6 Training setup and hyperparameter configuration

The models were trained using the processed PEMWE feature matrix and the combined Multi-PINN loss function. The training subset was used for model fitting, the validation subset was used to monitor validation loss during training, and the test subset was reserved for final evaluation. Both models were trained using the Adam optimiser. ReLU activation was used in the hidden layers, while the output layer used linear activation to predict the continuous $H_2$-flow-rate value. Model checkpointing was applied by monitoring validation loss and saving the best-performing model during training. The main architecture settings, optimiser, learning rate, batch size, number of epochs and physics-loss weights of 0.0001 used for each Multi-PINN model are summarised in Table 2.

Table 2. Neural network models hyperparameter configuration

| Model | Learning Rate | Hidden Units/Layers | Optimiser | Batch Size | Epochs |
| --- | --- | --- | --- | --- | --- |
| MLP | 0.001 | 128,64 / 2 layers | Adam | 4 | 500 |
| 1DCNN | 0.001 | 64 filters / 1 Conv layer | Adam | 128 | 500 |

## 3.7 Evaluation metrics

The predictive performance of the Multi-PINN models was evaluated using regression-based performance metrics. These metrics were used to assess how closely the predicted $H_2$-flow rate matched the experimentally measured $H_2$-flow rate. The final evaluation was carried out on the independent test set, while the training and validation results were used to monitor model behaviour during development. The metrics used in this study include coefficient of determination ($R^2$), mean squared error (MSE), normalised mean squared error (NMSE), mean absolute error (MAE), and Pearson correlation coefficient. These metrics evaluate model performance from different perspectives, including goodness of fit, average prediction error, error magnitude in the original unit, relative error with respect to target variance, explained variability, and linear agreement between measured and predicted values. To evaluate the performance of each model, Equations (10-14) from Baseer et al. (2025) were utilised as the key evaluation metrics.

### 3.7.1 Coefficient of determination

The coefficient of determination, $R^2$, measures how much of the variance in the measured $H_2$-flow rate is explained by the model prediction:

$$R^2 = 1 - \frac{\sum_{i=1}^{N}\left(H_{2,i}^{true} - H_{2,i}^{pred}\right)^2}{\sum_{i=1}^{N}\left(H_{2,i}^{true} - \overline{H_2^{true}}\right)^2} \tag{10}$$

### 3.7.2 Mean square error

The MSE measures the average squared difference between the measured and predicted $H_2$-flow rates:

$$MSE = \frac{1}{N}\sum_{i=1}^{N}\left(H_{2,i}^{true} - H_{2,i}^{pred}\right)^2 \tag{11}$$

### 3.7.3 Normalised mean squared error

The NMSE scales the MSE by the variance of the measured $H_2$-flow-rate values:

$$NMSE = \frac{MSE}{Var(H_2^{true})} \tag{12}$$

### 3.7.4 Mean absolute error

The MAE measures the average absolute difference between measured and predicted $H_2$-flow-rate values:

$$MAE = \frac{1}{N}\sum_{i=1}^{N}\left|H_{2,i}^{true} - H_{2,i}^{pred}\right| \tag{13}$$

### 3.7.5 Pearson correlation coefficient

The $\rho(r)$ measures the linear agreement between measured and predicted $H_2$-flow-rate values:

$$\rho(r) = \frac{\sum_{i=1}^{N}\left(H_{2,i}^{true} - \overline{H_2^{true}}\right)\left(H_{2,i}^{pred} - \overline{H_2^{pred}}\right)}{\sqrt{\sum_{i=1}^{N}\left(H_{2,i}^{true} - \overline{H_2^{true}}\right)^2 \sqrt{\sum_{i=1}^{N}\left(H_{2,i}^{pred} - \overline{H_2^{pred}}\right)^2}}} \tag{14}$$

where $N$ is the number of samples, $H_{2,i}^{true}$ is the experimentally measured $H_2$-flow rate for sample $i$, $H_{2,i}^{pred}$ is the predicted $H_2$-flow rate, $\overline{H_2^{true}}$ is the mean measured $H_2$-flow rate, and $\overline{H_2^{pred}}$ is the mean predicted $H_2$-flow rate. Higher values of $R^2$ and $\rho(r)$ indicate better model performance, while lower values of MSE, NMSE and MAE indicate lower prediction error.

## 3.8 Cross-validation

To further assess model robustness, 5-fold cross-validation was performed for the 1DCNN-Multi-PINN model using only the 725-sample training set. The separate validation set, and the independent 363-sample test set were excluded from the cross-validation procedure, with the test set retained only for final model evaluation.

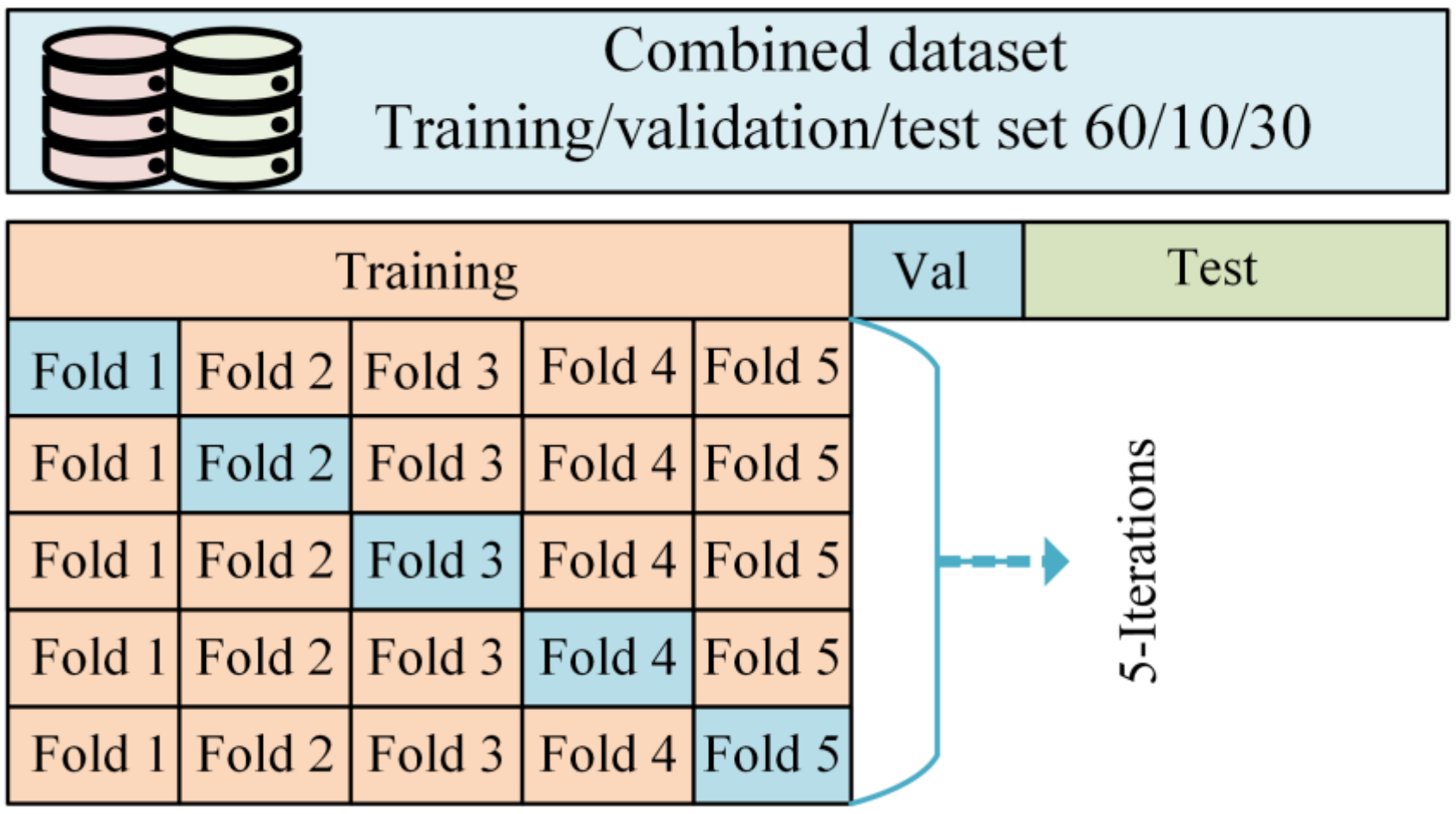

Figure 4. Schematic representation of the dataset split and 5-fold cross-validation procedure

Prior to fold generation, the training samples were randomly shuffled using a fixed random state of 42 and divided into five folds (Abedin et al., 2026). In each iteration, four folds were used for model training, and the remaining fold was used for validation. This process was repeated five times so that each fold served once as the validation fold, as illustrated in Figure 4. For each iteration, the preprocessing procedure was fitted using the corresponding fold-training data and then applied to the fold-validation data. The same Multi-PINN target structure was maintained across all folds, comprising the measured $H_2$-flow target, the Faraday-I target and the Faraday-CD target. The 1DCNN-Multi-PINN model was subsequently trained for each fold using the combined Multi-PINN loss function. Finally, the mean and standard deviation of the fold-level performance metrics were calculated to assess model stability across different training-validation partitions.

## 3.9 Statistical analysis

Statistical analysis was performed to examine the reliability of the Multi-PINN predictions and to compare the error behaviour of the models using the independent test-set predictions. Residuals were calculated as the difference between the experimentally measured and predicted $H_2$-flow rates, while absolute errors were used to assess the magnitude of prediction errors. Residual plots were used to examine the error patterns of each model, and absolute-error boxplots were used to compare the error distributions between the models. The Shapiro-Wilk test was applied to assess whether the absolute-error distributions followed a normal distribution (Souza et al., 2023). The null hypothesis assumes that the tested error distribution is normally distributed. A p-value below the significance level of 0.05 was considered sufficient to reject the null hypothesis, indicating non-normality.

Based on the normality assessment, non-parametric statistical tests were used for model comparison. The Kruskal-Wallis test was applied as an overall comparison of the absolute-error distributions between the evaluated Multi-PINN models (Chicco et al., 2025). The Wilcoxon signed-rank test was subsequently applied to the paired absolute errors because both models generated predictions for the same independent test samples (Galvão et al., 2022). A p-value below 0.05 was considered to indicate a statistically significant difference. Bootstrap CIs were also calculated to quantify the uncertainty associated with the reported performance metrics (Derwent, 2023). For each model, repeated bootstrap resampling was applied to the independent test-set predictions, and the performance metrics were recalculated for each resampled set. The 95% CIs were then obtained from the resulting bootstrap distributions.

## 3.10 SHAP-based explainability and inference-time measurement

SHAP analysis was performed to interpret the feature contributions learned by the 1DCNN-Multi-PINN model. The aim of this analysis was to examine whether the most influential input variables were physically meaningful for PEMWE $H_2$-flow prediction. SHAP values were used to quantify the contribution of each input feature to the predicted $H_2$-flow rate. The resulting feature-importance rankings and SHAP plots were then used to support the interpretation of the model behaviour (Chandrashekar et al., 2025). In addition to explainability, single-sample inference time was measured to assess the computational efficiency of the trained models. The inference-time analysis was carried out using the independent test set by measuring the time required by each trained model to generate one $H_2$-flow prediction (Naqvi et al., 2026). The average inference time per sample and the corresponding standard deviation were recorded for both models. This analysis was included to evaluate whether the proposed Multi-PINN models are suitable for fast prediction of PEMWE $H_2$-production.

# 4. Results and discussion

This section presents the results obtained from the proposed multi-PINN models for PEMWE $H_2$-flow-rate prediction. The performance of Multi-PINN models is first evaluated using regression-based metrics on the independent test set. The robustness of the 1DCNN-Multi-PINN model is then assessed using 5-fold cross-validation. Residual behaviour, absolute-error distribution, statistical significance testing, bootstrap confidence intervals, computational efficiency and SHAP-based explainability are also discussed to evaluate the reliability and interpretability of the proposed framework.

## 4.1 Predictive performance of the Multi-PINN models

The predictive performance of the Multi-PINN models on the independent test set is summarised in Table 3. Both models achieved high predictive accuracy, with $R^2$ values above 0.99 and Pearson correlation coefficients close to 1. This indicates that both Multi-PINN architectures were able to capture the relationship between PEMWE operating/design variables and $H_2$-flow-rate output.

Table 3. Test-set performance of the proposed Multi-PINN models.

| **Multi-PINN** | $R^2$ | MSE | NMSE | MAE | Pearson |
| --- | --- | --- | --- | --- | --- |
| 1DCNN | **0.99751** | **1152.678** | **0.00248** | 15.60227 | **0.99876** |
| MLP | 0.99510 | 2265.079 | 0.00489 | **8.29369** | 0.99778 |

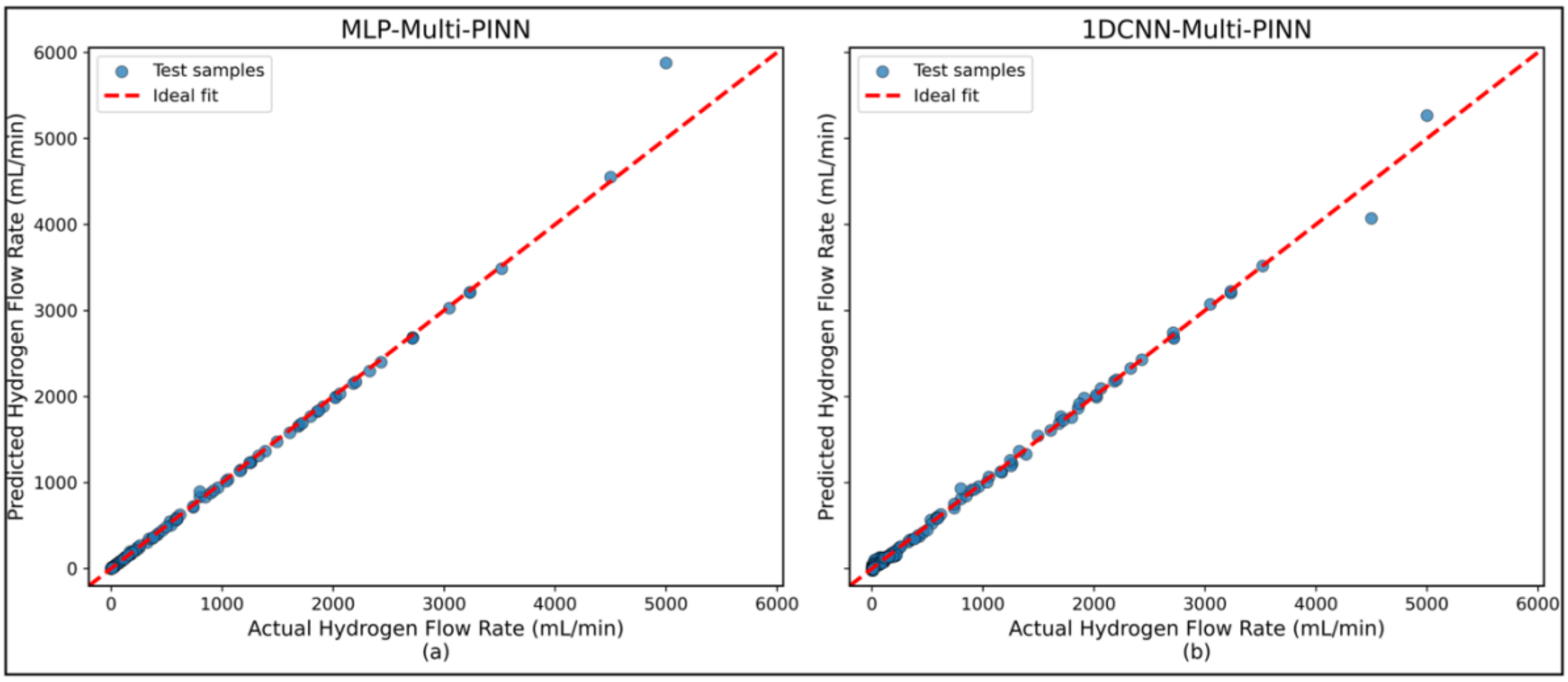

Figure 5. Actual and predicted $H_2$-flow-rate comparison for the models on the independent test set.

The 1DCNN-Multi-PINN achieved the highest $R^2$ value of 0.99751 and the lowest MSE and NMSE values, indicating a stronger overall fit and lower squared prediction error compared with the MLP-Multi-PINN. The Pearson correlation coefficient of 0.99876 further confirms the strong linear agreement between measured and predicted $H_2$-flow-rate values. Interestingly, the MLP-Multi-PINN produced the lower MAE value of 8.29369, suggesting that its average absolute error was smaller for many test samples, although its higher MSE indicates that it was more affected by large-error cases. Figure 5 compares the measured and predicted $H_2$-flow-rate values for the Multi-PINN models on the independent test set. The close alignment between the predicted values and the ideal-fit line confirms that both models were able to reproduce the overall $H_2$-production trend. The 1DCNN-Multi-PINN showed stronger overall agreement in terms of $R^2$, MSE, NMSE and Pearson correlation, while the MLP-Multi-PINN provided a lower average absolute error.

## 4.2 Cross-validation performance of the 1DCNN-Multi-PINN model

To further assess robustness and generalisation, 5-fold cross-validation was performed for the 1DCNN-Multi-PINN model. The cross-validation was carried out using only the 725-sample training set, while the independent 363-sample test set was kept separate and used only for final model evaluation. This avoided information leakage from the final test set. In the 5-fold cross-validation procedure, the training set was divided into five folds. In each iteration, four folds were used for model training, while the remaining fold was used for validation. This process was repeated five times so that each fold was used once as the validation fold. For each fold, the same preprocessing procedure and Multi-PINN target structure were applied, including the measured $H_2$-flow target, the Faraday-I target and the Faraday-CD target. As shown in Figure 6, the training and validation loss curves decrease rapidly during the early epochs and then gradually stabilise across the five folds. This indicates that the 1DCNN-Multi-PINN model converged effectively during cross-validation. The validation-loss curves follow the same general trend as the training-loss curves, suggesting stable learning behaviour without clear evidence of severe overfitting. Although small fold-to-fold variations are observed, the overall convergence pattern remains consistent across the five validation folds.

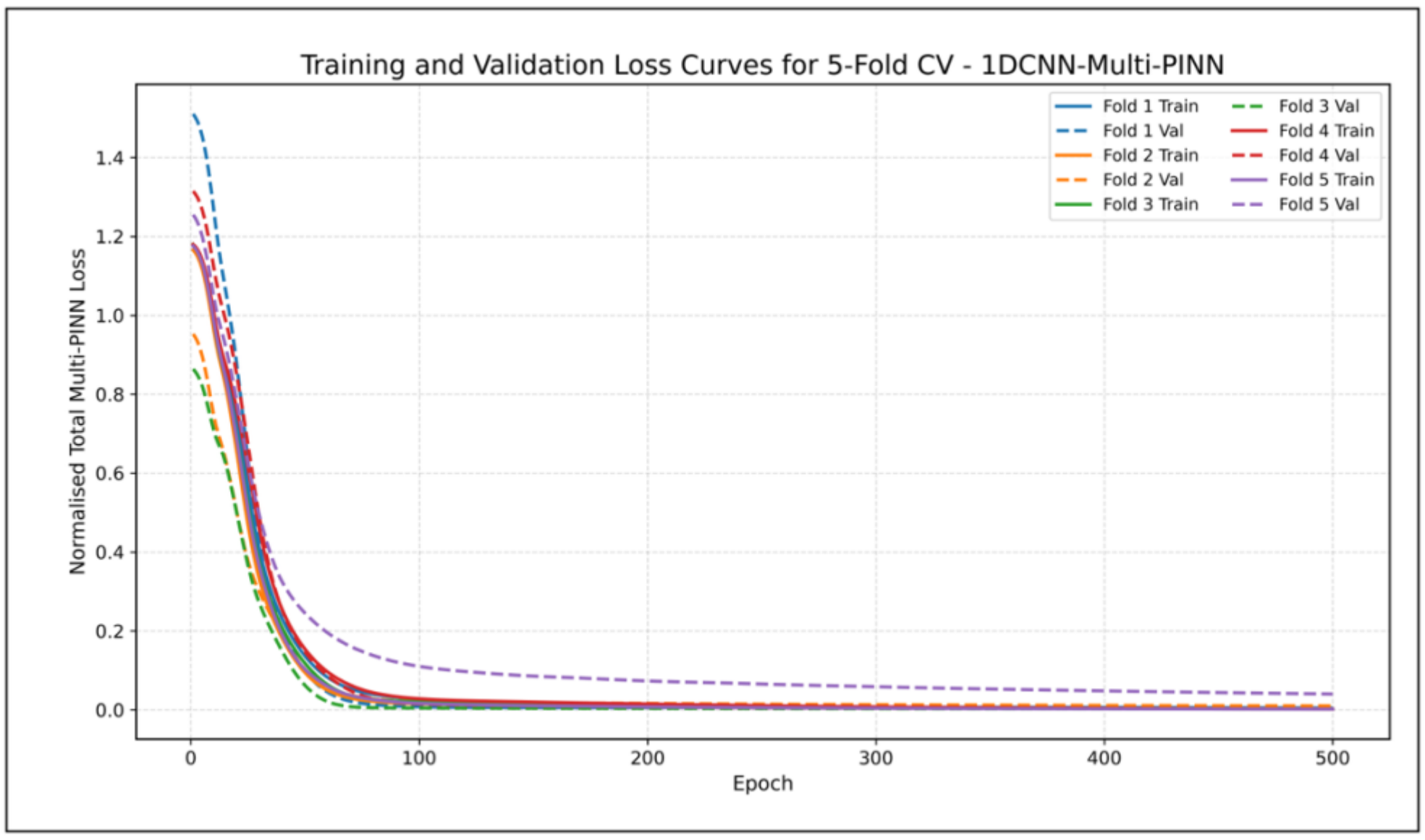

Figure 6. Training and validation loss curves of the 1DCNN-Multi-PINN model during 5-fold cross-validation.

Table 4 summarises the validation-fold performance of the 1DCNN-Multi-PINN model. The table reports the mean, standard deviation, minimum, $25^{th}$ percentile, median, $75^{th}$ percentile, independent test value and the difference between the cross-validation mean and the independent test value. The difference was calculated as the cross-validation mean minus the independent test value.

Table 4. Five-fold cross-validation performance of the 1DCNN-Multi-PINN model.

| Metric | Mean | Std | Min | 25% | 50% | 75% | Test Value | Difference |
|---|---|---|---|---|---|---|---|---|
| $R^2$ | 0.98852 | 0.01496 | 0.96300 | 0.98713 | 0.99646 | 0.99772 | 0.99751 | -0.00898 |
| MSE | 3896.89555 | 5364.29268 | 608.29376 | 640.79840 | 1419.06335 | 3568.59570 | 1152.67800 | 2744.21755 |
| NMSE | 0.01147 | 0.01496 | 0.00171 | 0.00227 | 0.00353 | 0.01286 | 0.00248 | 0.00898 |
| MAE | 18.73651 | 3.83503 | 16.28408 | 16.42971 | 16.51162 | 19.21563 | 15.60227 | 3.13424 |
| Pearson | 0.99482 | 0.00651 | 0.98381 | 0.99391 | 0.99832 | 0.99891 | 0.99876 | -0.00393 |

The cross-validation results show that the 1DCNN-Multi-PINN model maintained strong predictive performance across the validation folds. The mean $R^2$ value was 0.98852, with a median value of 0.99646, indicating that the model explained most of the variance in the measured $H_2$-flow-rate values. The mean Pearson correlation coefficient was 0.99482, with a median value of 0.99832, confirming strong agreement between measured and predicted $H_2$-flow-rate values. The error-based metrics also show good predictive behaviour. The mean MAE was 18.73651 mL $min^{-1}$, while the median MAE was 16.51162 mL $min^{-1}$. The mean NMSE was 0.01147, with a median value of 0.00353, showing that the prediction error remained low relative to the variance of the measured $H_2$-flow-rate values.

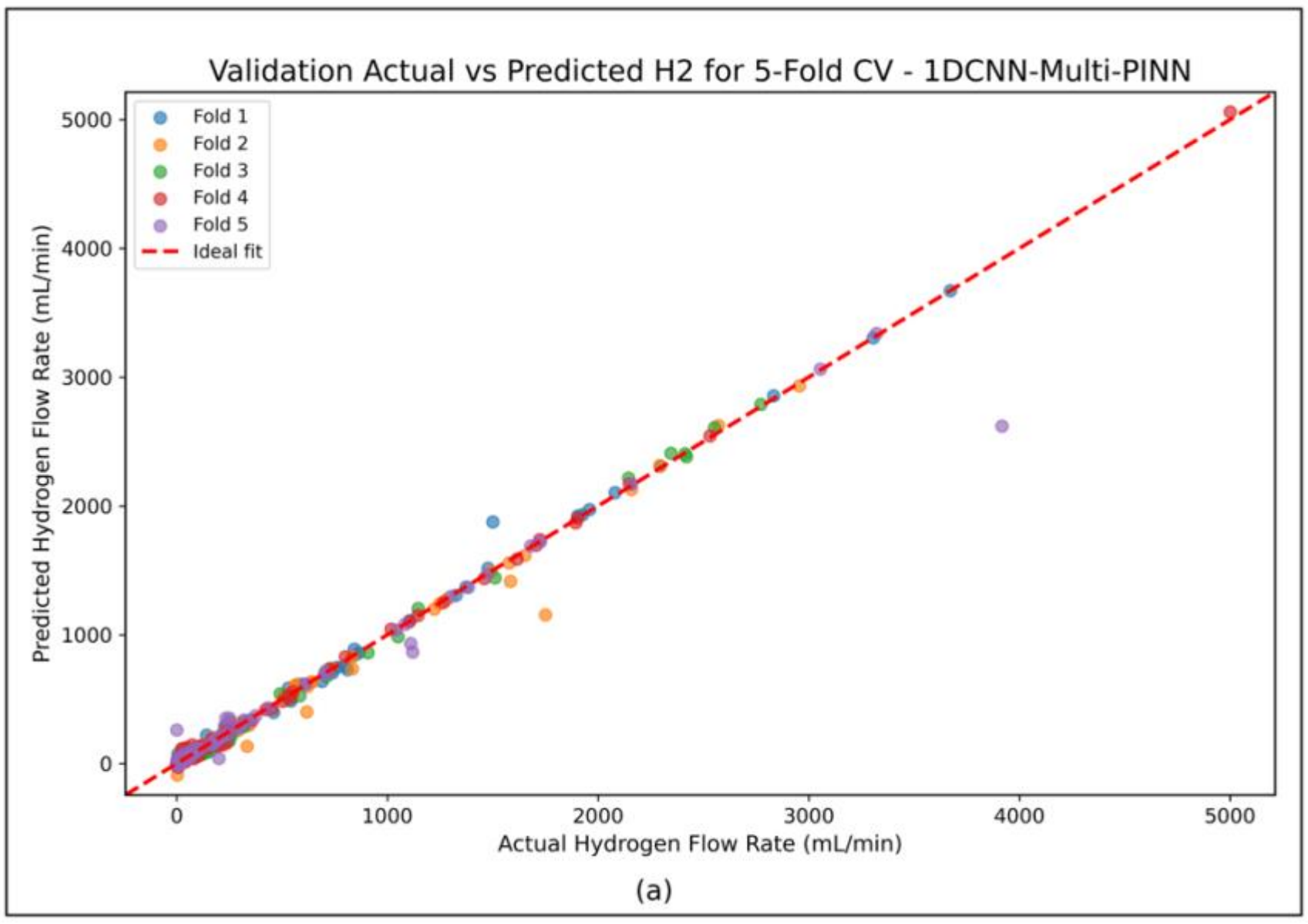

Figure 7 (a). Five-fold cross-validation actual versus predicted $H_2$-flow-rate values for the 1DCNN-Multi-PINN model using complete validation

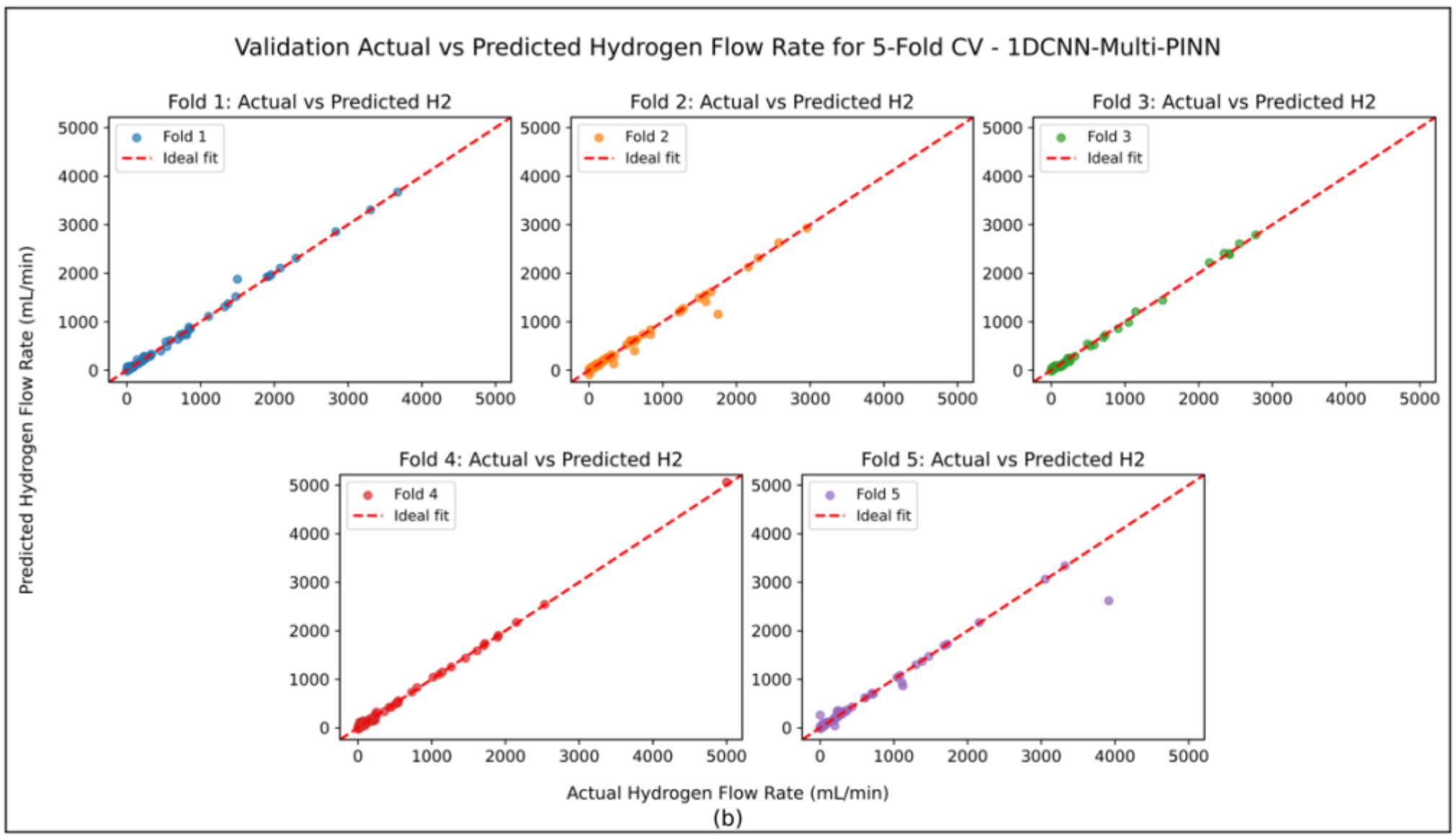

Figure 7 (b). Fold-wise validation predictions for the 1DCNN-Multi-PINN model.

The larger standard deviation observed for MSE suggests that some validation folds contained more difficult samples with larger prediction errors, as MSE is more sensitive to large deviations than MAE. The comparison with the independent test value shows that the test-set performance was broadly consistent with the cross-validation behaviour. The test $R^2$ and Pearson values were slightly higher than the cross-validation means, while the test MSE, NMSE and MAE were lower than the corresponding cross-validation means. This indicates that the final model generalised well to unseen test data. Figure 7 presents the actual versus predicted $H_2$-flow-rate values obtained from the validation folds during 5-fold cross-validation. Figure 7(a) shows the combined validation-fold predictions in a single plot, where each colour represents one-fold. Figure 7(b) shows the same validation-fold results separately for each fold, allowing the prediction behaviour of individual folds to be inspected. In both plots, the red dashed line represents the ideal prediction line, where the predicted $H_2$-flow rate is equal to the measured $H_2$-flow rate.

## 4.3 Residual behaviour and error analysis

Residual and absolute-error analyses were carried out using the independent test-set predictions to further examine the prediction behaviour of the models. The residual error was calculated as the difference between the experimentally measured $H_2$-flow rate and the predicted $H_2$-flow rate. The residual plots were used to examine how the prediction errors varied across the predicted $H_2$-flow-rate range, while the absolute-error distributions were used to compare the magnitude of prediction errors between the two models. Figure 8 shows the residual plots for the two Multi-PINN models. In both cases, most residuals are concentrated close to the zero-error line, indicating good agreement between measured and predicted $H_2$-flow-rate values for most test samples. However, a small number of larger residuals can be observed, particularly at higher predicted $H_2$-flow-rate values. This suggests that some high-flow-rate samples were more difficult to predict accurately.

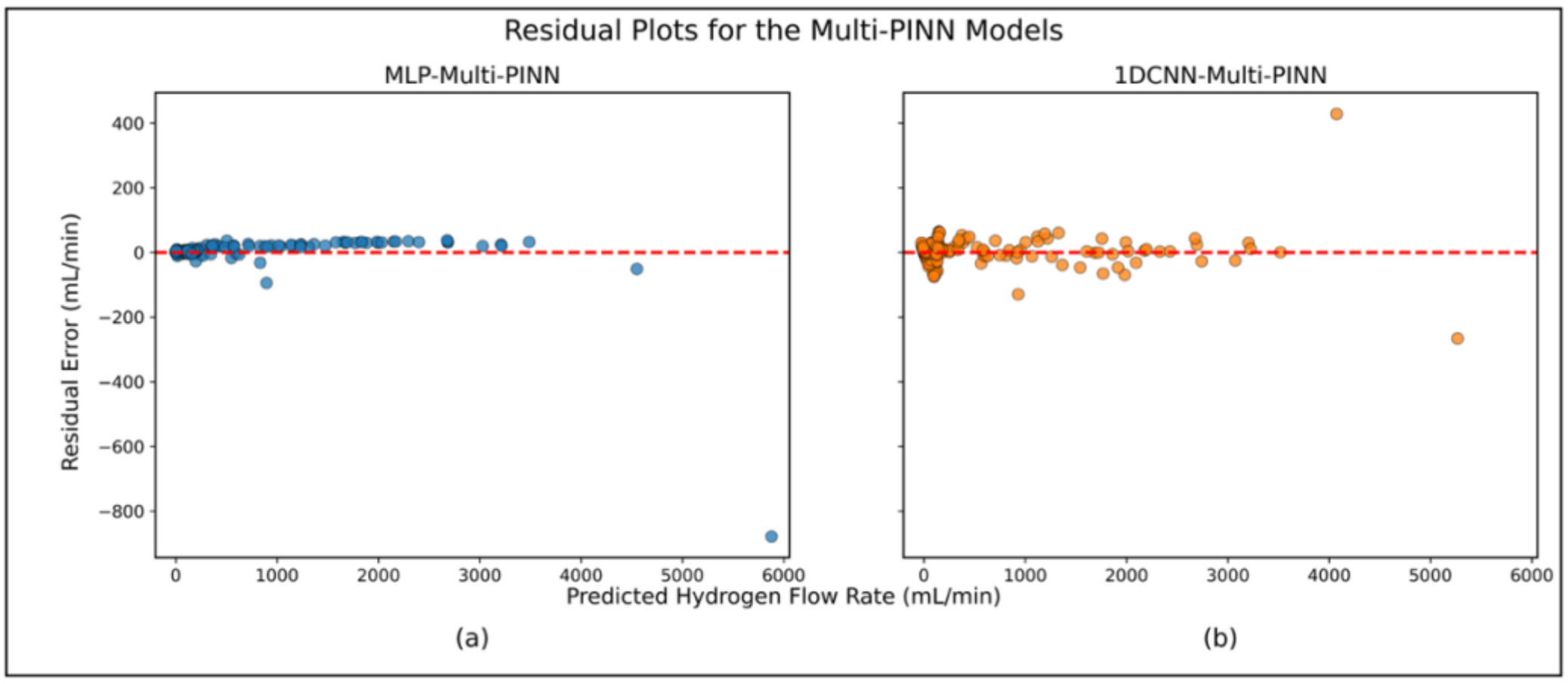

Figure 8. Residual plots of the proposed multi-PINN models on the independent test set: (a) MLP-Multi-PINN and (b) 1DCNN-Multi-PINN.

Figure 9 presents the absolute-error distributions for the models. Most absolute errors are located close to zero, showing that both models produced low prediction errors for the majority of test samples. The MLP-Multi-PINN achieved the lower MAE value, suggesting lower average absolute error across many samples. However, the presence of a large outlier indicates that it was affected by a small number of high-error cases. The 1DCNN-Multi-PINN showed stronger overall performance in terms of $R^2$, MSE, NMSE and Pearson correlation, although its absolute-error distribution includes several moderate-error outliers. The residual and absolute-error analyses show that both Multi-PINN models achieved strong predictive performance on the independent test set. The MLP-Multi-PINN produced lower average absolute error, while the 1DCNN-Multi-PINN provided stronger overall regression performance and better agreement with the measured $H_2$-flow-rate trend.

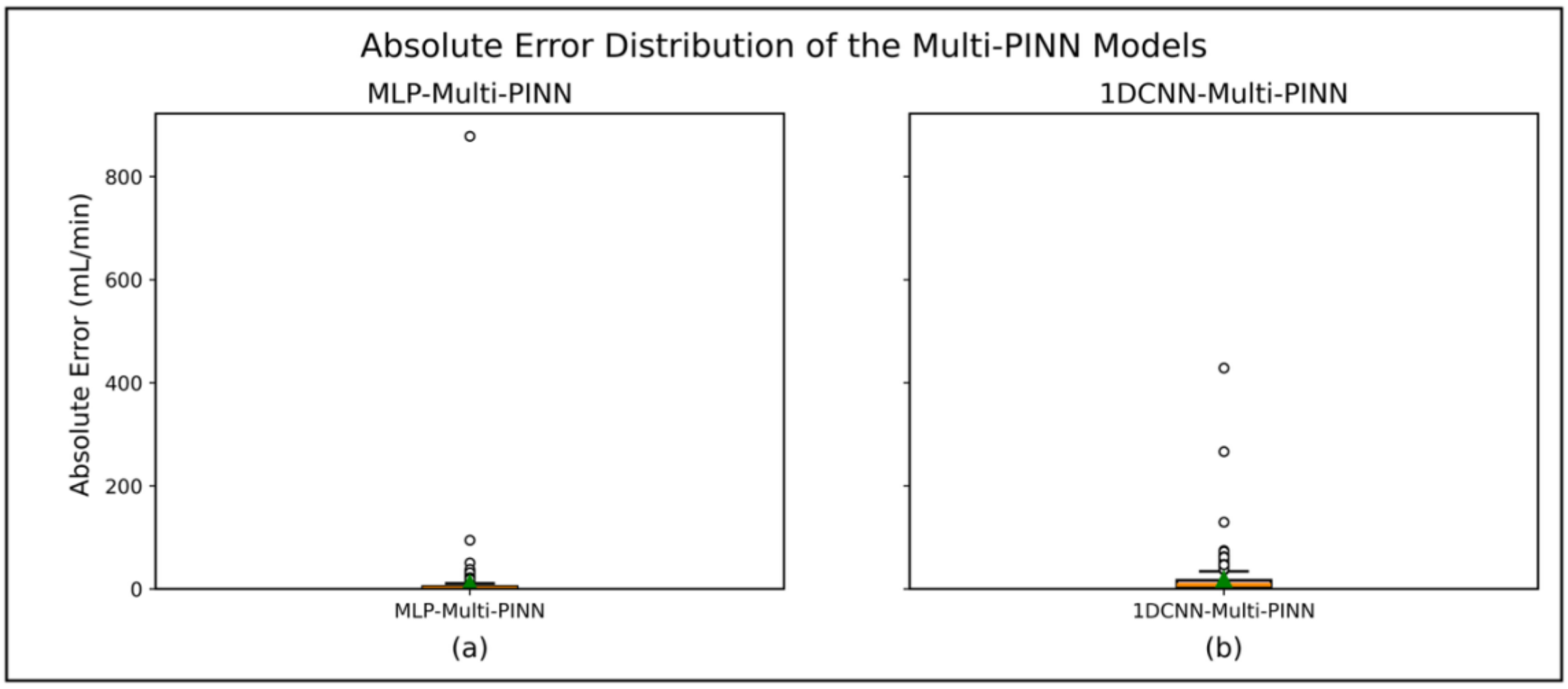

Figure 9. Absolute-error distribution of the proposed multi-PINN models on the independent test set: (a) MLP-Multi-PINN and (b) 1DCNN-Multi-PINN.

## 4.4 Statistical analysis

Statistical tests were performed to examine the reliability of the model predictions and to determine whether the prediction-error distributions differed significantly between the two Multi-PINN models. The Shapiro-Wilk test was first applied to assess the normality of the absolute-error distributions. The results are shown in Table 5. For both models, the p-values are below the significance level of 0.05. This indicates that the null hypothesis of normality can be rejected, meaning that the absolute-error distributions are non-normal. Therefore, non-parametric tests were used for further statistical comparison.

Table 5. Shapiro-Wilk normality test results for the multi-PINN absolute-error distributions.

| **Model** | **Statistic** | **p-value** |
| --- | --- | --- |
| 1DCNN-Multi-PINN | 0.38077 | 2.67065E-33 |
| MLP-Multi-PINN | 0.10346 | 4.71988E-38 |

The Kruskal-Wallis test was applied to examine whether the absolute-error distributions differed significantly between the evaluated Multi-PINN models. Table 6 presents the Kruskal-Wallis test results. The p-value was below the significance level of 0.05, indicating a statistically significant difference between the absolute-error distributions of the two models.

Table 6. Kruskal-Wallis test results for the absolute-error distributions of the proposed Multi-PINN models.

| **Comparison** | **H-Statistic** | **p-value** |
| --- | --- | --- |
| Multi-PINN models | 143.8085 | 3.91E-33 |

Pairwise comparison was then performed using the Wilcoxon signed-rank test, as described in Section 3.9. The test was applied to the paired absolute errors of the MLP-Multi-PINN and 1DCNN-Multi-PINN models on the independent test set. Table 7 presents the pairwise comparison between the two models, with the p-value obtained from the Wilcoxon signed-rank test.

Table 7. Wilcoxon signed-rank test for pairwise comparison of paired absolute errors.

| **Model** | MLP-Multi-PINN | 1DCNN-Multi-PINN |
| --- | --- | --- |
| MLP-Multi-PINN | - | $\mathbf{6.913 \times 10^{-21}}$ |
| 1DCNN-Multi-PINN | $\mathbf{6.913 \times 10^{-21}}$ | - |

As shown in Table 7, the comparison between the MLP-Multi-PINN and 1DCNN-Multi-PINN produced a p-value of $6.913 \times 10^{-21}$, which is below the 0.05 significance level. This indicates that the paired absolute errors of the two models are statistically different. Therefore, although both models achieved high predictive accuracy, they did not exhibit identical error behaviour on the independent test set. This finding supports the results reported in the performance and error analyses. The MLP-Multi-PINN achieved a lower MAE, indicating lower average absolute error across the test samples, while the 1DCNN-Multi-PINN achieved stronger $R^2$, MSE, NMSE and Pearson correlation values, indicating better overall regression fit and stronger agreement with the measured $H_2$-flow-rate trend. The Wilcoxon signed-rank test confirms that the two Multi-PINN architectures produce statistically different prediction-error distributions.

## 4.5 Bootstrap confidence intervals

Bootstrap CIs were calculated to quantify the uncertainty associated with the reported performance metrics. For each model, repeated bootstrap resampling was applied to the independent test-set predictions, and the performance metrics were recalculated for each resampled set. The 95% CIs for $R^2$, MSE and MAE are shown in Table 8.

Table 8. Bootstrap 95% confidence intervals for multi-PINN model performance.

| Model | $R^2$ 95% CI | MSE 95% CI | MAE 95% CI |
| --- | --- | --- | --- |
| **MLP-Multi-PINN** | (0.98691, 0.99974) | (102.09469, 6549.54617) | (5.13626, 13.64220) |
| **1DCNN-Multi-PINN** | (0.99554, 0.99893) | (389.18750, 2423.75311) | (12.76814, 19.04070) |

The CIs show that both models maintained strong predictive performance under bootstrap resampling. The $R^2$ CIs remain close to 1, confirming stable explanatory capability. The wider MSE CIs indicate that squared-error performance is influenced by a small number of larger prediction errors, which is consistent with the outliers observed in the residual and absolute-error plots. The MAE CIs further support the lower average absolute-error behaviour of the MLP-Multi-PINN, while the 1DCNN-Multi-PINN retains stronger overall fit based on $R^2$, MSE, NMSE and Pearson correlation.

## 4.6 Computational efficiency

In addition to predictive accuracy and statistical robustness, computational efficiency was assessed using training time and single-sample inference time. The results are shown in Table 9. Both models were trained and tested on the same hardware environment (NVIDIA RTX 6000 Ada Generation (49.1 GB VRAM), 125 GB RAM) to ensure fair comparison. The 1DCNN-Multi-PINN required less training time than the MLP-Multi-PINN, completing training in 34.2826 s compared with 103.9290 s for the MLP-Multi-PINN. However, the MLP-Multi-PINN achieved a slightly lower average inference time per sample, with 1.13394 ms compared with 1.74111 ms for the 1DCNN-Multi-PINN. Both inference times are very small, indicating that the trained Multi-PINN models can generate $H_2$-flow predictions rapidly once training is complete.

Table 9. Comparison of training, average inference times and average inference Std Dev per sample for multi-PINN models

| Multi-PINN | Training Time (s) | Average Inference Time per sample (ms) | Average Inference Std Dev per sample(ms) | Environment |
| --- | --- | --- | --- | --- |
| **1DCNN** | 34.2826 | 1.74111 | 0.03957 | NVIDIA RTX 6000 Ada Generation (49.1 GB VRAM), 125 GB RAM |
| **MLP** | 103.9290 | 1.13394 | 0.03126 | |

These results suggest that both models are computationally practical for fast digital prediction of PEMWE $H_2$-production. The 1DCNN-Multi-PINN provides stronger overall regression performance and shorter training time, while the MLP-Multi-PINN provides slightly faster single-sample inference and lower MAE.

## 4.7 SHAP-based explainability

SHAP analysis was performed to examine the contribution of individual input features to the predictions of the 1DCNN-Multi-PINN model. Figure 10(a) presents the global feature importance based on the mean absolute SHAP values. Power was identified as the most influential feature, followed by power density, cell voltage, cell current, anode catalyst type, cell current density and water flow rate. The substantially larger mean absolute SHAP value obtained for power indicates that variations in power had the strongest overall influence on the predicted $H_2$-flow rate.

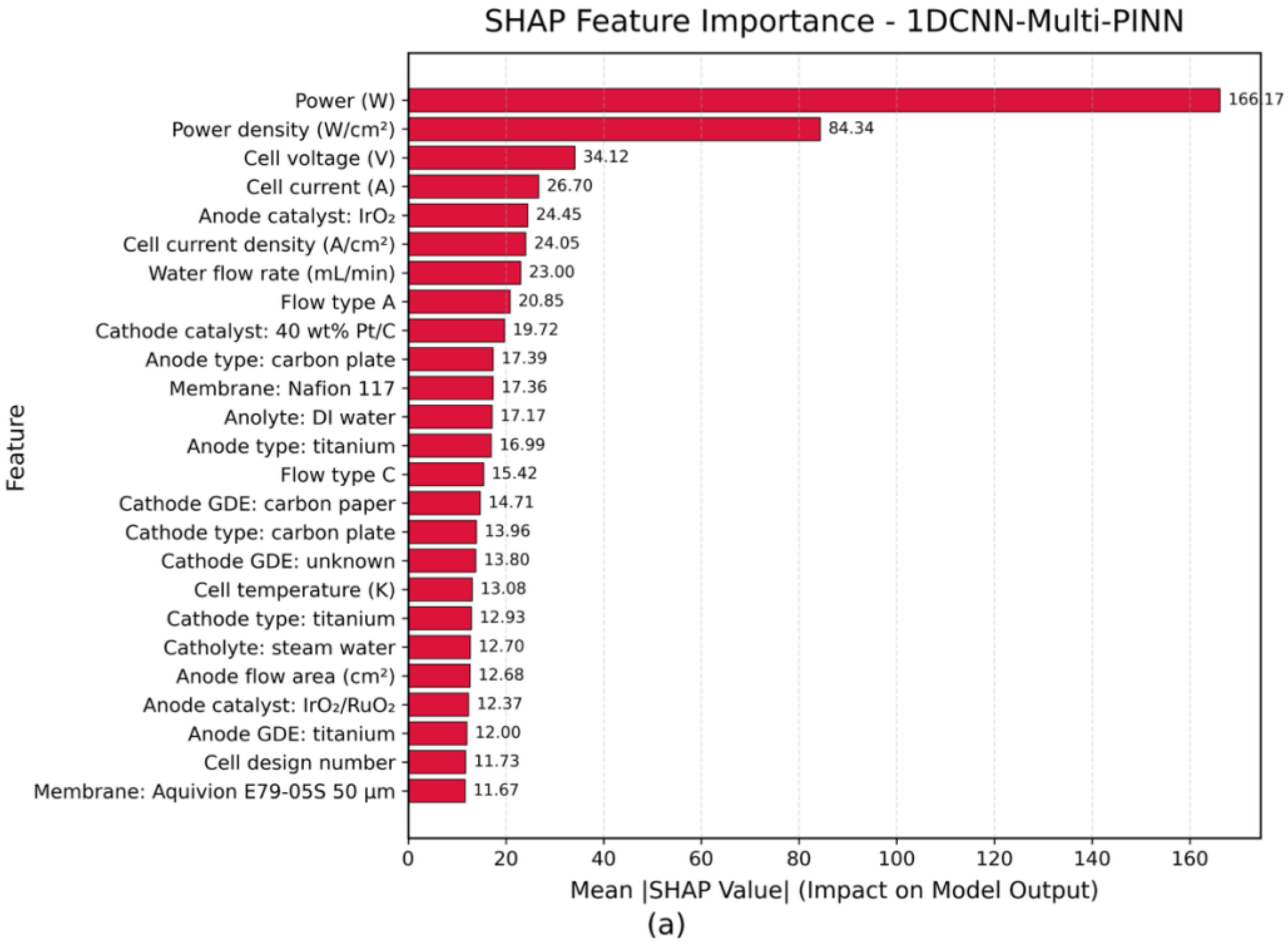

Figure 10 (a). SHAP-based explainability analysis of the 1DCNN-Multi-PINN model: Feature importance based on mean absolute SHAP values

Figure 10 (b) presents the corresponding SHAP *beeswarm* plot, which provides information on both the magnitude and direction of the feature contributions across the 100 test samples used for the explainability analysis. Each point represents the SHAP contribution of an individual sample, while the colour indicates the corresponding feature value, ranging from low values in blue to high values in red. For the most influential variables, particularly power and power density, higher feature values are generally associated with positive SHAP values, indicating an increase in the predicted $H_2$-flow rate. In contrast, lower feature values tend to produce smaller or negative contributions. Similar directional behaviour can also be observed for cell voltage and cell current. The SHAP results indicate that the 1DCNN-Multi-PINN model primarily relies on physically relevant electrochemical and operating variables, particularly power-related quantities, when predicting $H_2$-production.

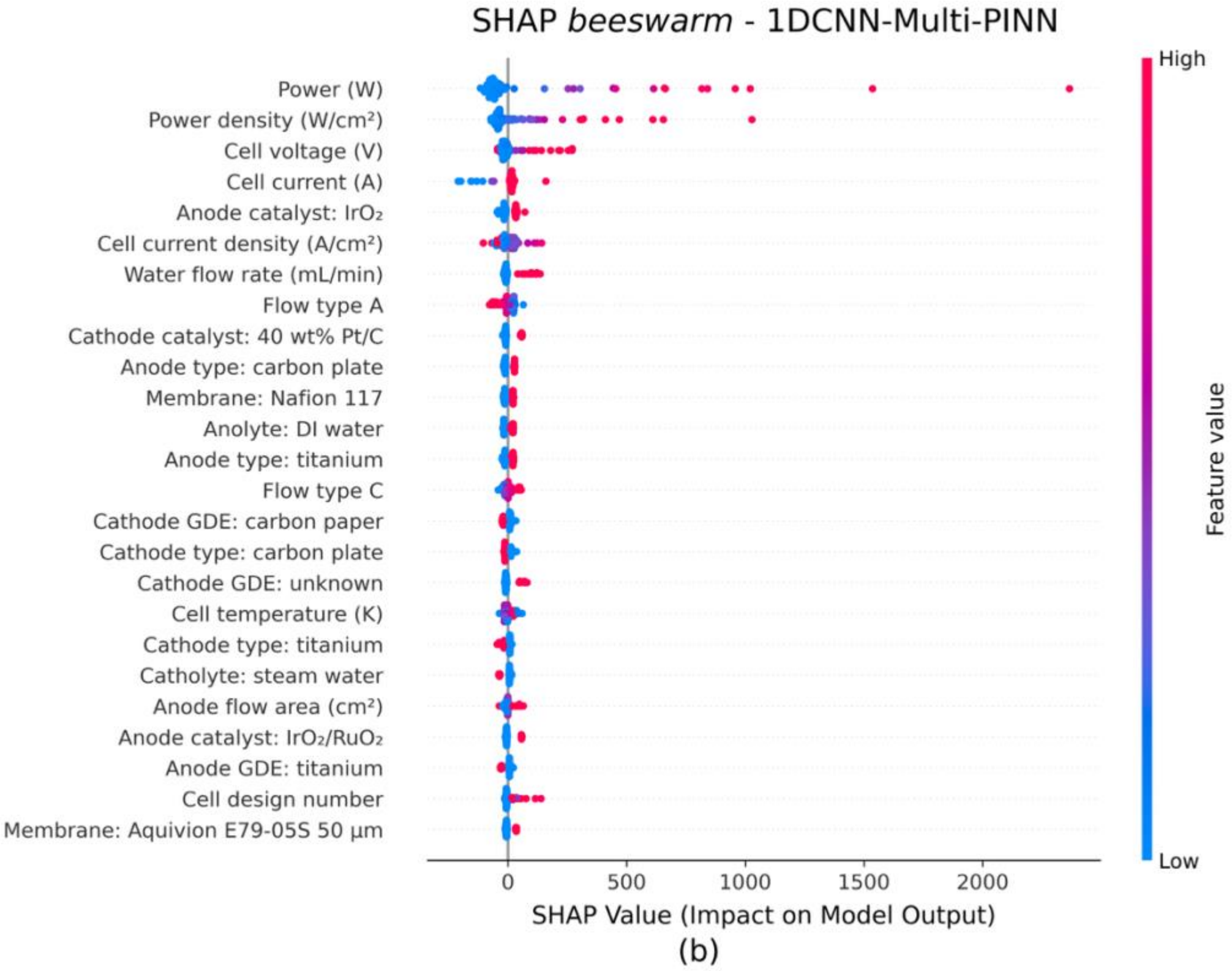

Figure 10 (b). SHAP-based explainability analysis of the 1DCNN-Multi-PINN model: SHAP *beeswarm* plot showing the magnitude and direction of feature contributions

## 4.8 Discussion

The results demonstrate that the proposed Multi-PINN framework can provide accurate $H_2$-flow prediction while incorporating electrochemical information directly into neural-network training. Both architectures achieved high predictive accuracy on the independent test set, although their error characteristics differed. The 1DCNN-Multi-PINN achieved stronger overall regression performance in terms of $R^2$, MSE, NMSE and Pearson correlation, whereas the MLP-Multi-PINN achieved the lower MAE. This indicates that the two architectures capture the PEMWE input-output relationship differently: the MLP-Multi-PINN produced smaller absolute errors for many test samples, while the 1DCNN-Multi-PINN provided stronger overall agreement with the measured $H_2$-flow trend and was less affected in the squared-error-based evaluation. The high predictive performance is particularly relevant because the models were not trained solely to minimise the discrepancy between measured and predicted $H_2$-flow. The proposed loss formulation also incorporated $H_2$-production guidance derived from direct cell current through Faraday’s law and from current density combined with electrode area. Faraday’s law provides the fundamental electrochemical relationship between electrical charge transfer and $H_2$-generation, while current density is a central operating descriptor of PEMWE performance (Wang et al., 2022; Yodwong et al., 2020; Järvinen et al., 2022). The present results therefore show that these physically meaningful relationships can be incorporated as soft training constraints while retaining high predictive accuracy. This is consistent with the broader concept of physics-informed ML, in which physical knowledge is introduced into the learning process to improve the physical basis and interpretability of data-driven models (Raissi et al., 2019; Karniadakis et al., 2021). More recent work has similarly demonstrated the value of physics-guided learning for electrochemical and water-electrolysis modelling, including multiphysics surrogate modelling in alkaline electrolysers and physics-residual networks for PEMWE applications (Yan et al., 2026; Kim et al., 2026).

The present framework also extends our earlier PEMWE surrogate-modelling work, in which ML and DL models demonstrated that $H_2$-flow can be predicted accurately from heterogeneous experimental operating and cell-design variables (Baseer et al., 2025). The important distinction in the present study is that electrochemical $H_2$-production relationships are included directly in the training objective rather than being used only for post-hoc interpretation. This addresses an important limitation of purely empirical surrogate modelling, where strong predictive performance does not necessarily demonstrate that the learned relationships are physically meaningful. Previous PEMWE studies have shown that ML models can predict $H_2$-production and operating behaviour effectively from experimental data (Ozdemir and Pektezel, 2024; Shomope et al., 2025; Hayatzadeh et al., 2024). The present results complement these studies by showing that physics-guided targets can be integrated with neural-network regression for $H_2$-flow prediction without sacrificing predictive performance. The cross-validation analysis further supports the robustness of the 1DCNN-Multi-PINN model. Training and validation losses showed consistent convergence across the five folds, while the mean $R^2$ of 0.98852 and mean Pearson correlation of 0.99482 indicate that strong predictive behaviour was maintained under different training-validation partitions. The independent test-set performance was also broadly consistent with the cross-validation results. This is important because performance obtained from a single train-test split can depend on the samples assigned to each subset. The relatively larger variation observed for MSE across folds is consistent with the residual analysis, which showed that a small number of samples, particularly at higher $H_2$-flow rates, produced substantially larger errors. Because MSE gives greater weight to large deviations, these samples have a stronger influence on MSE than on MAE. The combined cross-validation and independent-test analysis therefore provides a more complete assessment of generalisation than a single performance metric alone.

The statistical analysis provides additional evidence that both Multi-PINN architectures exhibit different error behaviour. The Shapiro-Wilk test indicated non-normal absolute-error distributions for both models, supporting the use of non-parametric statistical procedures (Souza et al., 2023). The Kruskal-Wallis test identified a significant difference between the model error distributions, and the Wilcoxon signed-rank test produced a p-value of $6.913x10^{-21}$ for the paired absolute errors. The latter result confirms that the error patterns produced by the two architectures are statistically different rather than simply reflecting small numerical differences in the reported metrics. The bootstrap CIs provide a complementary view of uncertainty. Both models retained $R^2$ CIs close to one, whereas the substantially wider MSE intervals reflect the influence of occasional high-error samples. These findings reinforce the importance of considering residual behaviour, statistical testing and uncertainty alongside conventional point estimates when evaluating PEMWE prediction models. The SHAP analysis provides further evidence that the learned relationships are consistent with physically relevant PEMWE behaviour. For the 1DCNN-Multi-PINN, power was the dominant feature, followed by power density, cell voltage, cell current, current density and water-flow rate. These variables are closely associated with the electrochemical operating state of an electrolyser. $H_2$-generation is fundamentally linked to electrical current through Faraday’s law, while voltage and current density are central variables in PEMWE performance and polarisation behaviour (Wang et al., 2022; Kumar and Lim, 2023). The strong influence of power and power density is also consistent with previous data-driven PEMWE studies that identified electrical and operating variables as important predictors of $H_2$-production (Baseer et al., 2025; Shomope et al., 2025). The SHAP *beeswarm* analysis further showed that higher values of power and power density generally contributed positively to predicted $H_2$-flow. Thus, the explainability results support the interpretation that the Multi-PINN is not relying only on arbitrary statistical associations but is learning relationships that are broadly consistent with known PEMWE behaviour. This is particularly important for physics-informed AI, where interpretability should complement predictive accuracy rather than be treated as a separate post-processing exercise.

Computational performance is another important outcome of the study. Both trained models produced single-sample predictions at ms scale, with average inference times of approximately 1.13 ms for the MLP-Multi-PINN and 1.74 ms for the 1DCNN-Multi-PINN. The 1DCNN-Multi-PINN required substantially less training time, whereas the MLP-Multi-PINN provided slightly faster inference. Because the physics-guided constraints are required only during training and are not recalculated during inference, the proposed formulation retains the computational simplicity of a neural-network surrogate once training is complete. This characteristic is valuable for applications requiring repeated or rapid $H_2$-production estimates, such as digital monitoring, optimisation or renewable-integrated PEMWE operation. PEMWE is particularly attractive for renewable-energy integration because of its dynamic response capability under variable electrical input (Martinez Lopez et al., 2023). The low inference cost observed here therefore provides a useful basis for future development towards operational digital tools, although real-time deployment would require validation under continuously varying experimental conditions.

Several limitations should nevertheless be considered. First, the dataset contains 1,210 observations compiled from previously reported PEMWE datasets covering heterogeneous operating and cell configurations. Although this diversity is useful for developing a general prediction model, the independent test set originates from the same combined dataset rather than from a separate experimental campaign. External validation using measurements from different PEMWE systems would therefore provide a stronger assessment of transferability. Second, the physics-loss weights were fixed at 0.0001 in the present study. The results demonstrate effective performance for this configuration, but they do not establish that these weights are optimal; future work should investigate systematic physics-loss-weight sensitivity or adaptive weighting. Third, the embedded physics primarily represents Faraday-law $H_2$-production and the current-density/electrode-area relation. Additional electrochemical effects, including voltage losses, temperature-dependent kinetics, mass transport, efficiency variation and degradation behaviour, could be incorporated into future formulations.

The findings show that combining measured PEMWE data with soft electrochemical guidance can provide a useful balance between predictive accuracy, physical interpretability and computational efficiency. Rather than replacing experimental data with theoretical $H_2$-production values, the proposed Multi-PINN retains the measured $H_2$-flow as the primary learning target while using Faraday-current and current-density/electrode-area relationships as additional guidance. This combination is important for heterogeneous PEMWE datasets in which purely mechanistic models may be difficult to parameterise and purely data-driven models may provide limited physical assurance. The proposed framework therefore provides a promising basis for further development of reliable and explainable AI models for PEMWE monitoring, optimisation and renewable-integrated $H_2$-production systems.

# 5 Conclusion

We developed and evaluated a Multi-PINN framework for $H_2$-flow prediction in PEMWE. The proposed framework combines experimentally measured PEMWE data with electrochemical knowledge by incorporating two physics-guided $H_2$-production targets during training. The first target is derived from direct cell current using Faraday’s law, while the second is obtained from current density and electrode area before applying the Faraday relation. The framework was implemented using MLP-Multi-PINN and 1DCNN-Multi-PINN architectures and evaluated under the same preprocessing, data-partitioning and assessment procedures. Predictive performance was examined together with cross-validation, residual and error behaviour, statistical robustness, uncertainty, computational efficiency and SHAP-based explainability.

The key conclusions from this study are as follows:

- Both Multi-PINN architectures achieved strong $H_2$-flow prediction performance on the independent test set, demonstrating that electrochemical physics can be incorporated into neural-network training while maintaining high predictive accuracy.
- The 1DCNN-Multi-PINN demonstrated stronger overall regression performance based on $R^2$, MSE, NMSE and Pearson correlation, whereas the MLP-Multi-PINN produced a lower average absolute error. This shows that the two neural-network backbones exhibit different prediction-error characteristics within the same physics-informed framework.
- The incorporation of Faraday-law $H_2$-production and the current-density/electrode-area relation provided physically meaningful guidance during training without increasing the complexity of the prediction stage. Once trained, both models generated $H_2$-flow predictions directly from the input features without requiring additional physics calculations.
- The 5-fold cross-validation results for the 1DCNN-Multi-PINN showed consistent training and validation behaviour across different data partitions. The agreement between cross-validation and independent test-set performance supports the robustness and generalisation capability of the proposed model.
- Residual and absolute-error analyses showed that most prediction errors remained close to zero, although a small number of larger errors were observed, particularly for some high $H_2$-flow-rate conditions. The statistical analyses further confirmed that the two Multi-PINN architectures exhibit significantly different prediction-error distributions.
- Bootstrap CIs supported the stability of the predictive performance under repeated resampling, while also showing that squared-error measures were more sensitive to a small number of larger prediction errors. This highlights the importance of evaluating model reliability using uncertainty and error-distribution analyses in addition to conventional point-performance metrics.
- Both models achieved ms-level single-sample inference, demonstrating that physics-informed training can be combined with rapid prediction. The 1DCNN-Multi-PINN required less training time, while the MLP-Multi-PINN provided slightly faster inference, showing different computational advantages between the two architectures.
- SHAP-based explainability showed that the learned predictions were mainly influenced by physically relevant PEMWE variables, particularly power, power density, cell voltage, current and current density. The directional SHAP behaviour further supported the consistency of the learned relationships with expected electrochemical $H_2$-production behaviour.

The results demonstrate that PINNs can provide an effective balance between predictive accuracy, physical interpretability, statistical robustness and computational efficiency for PEMWE $H_2$-flow prediction. In particular, the proposed framework extends conventional data-driven surrogate modelling by incorporating electrochemical $H_2$-production knowledge directly into neural-network training rather than relying solely on statistical relationships in the experimental data. The combination of physics-guided learning and explainability provides a useful basis for developing more trustworthy digital models for PEMWE monitoring, analysis and renewable-integrated $H_2$-production applications.

Future work should extend the framework by investigating different physics-loss weighting strategies and incorporating additional electrochemical relationships associated with Faradaic efficiency, voltage losses, temperature-dependent kinetics, mass transport and electrolyser degradation. Further validation using completely independent experimental datasets and operational data from industrial-scale PEMWE systems would help assess model transferability across different cell designs and operating conditions. The framework can also be extended to dynamic renewable-powered electrolysis by incorporating time-varying electricity input, real-time sensor measurements and uncertainty-aware forecasting. Integration with optimisation and control approaches could further support $H_2$-production scheduling, operational optimisation and real-time energy-management applications.

## Authorship Statement

**Mohammad Abdul Baseer**: Writing original draft, Visualization, Validation, Methodology, Investigation, Data curation, Conceptualization. **Alex Álisson Bandeira Santos**: Formal analysis, Visualization. **Prashant Kumar**: Writing review & editing, Supervision, Project administration, Formal analysis, Visualization. **Erick Giovani Sperandio Nascimento**: Conceptualization, Writing original draft, review & editing, Visualization, Validation, Supervision, Software, Resources, Project administration, Methodology, Funding acquisition, Formal analysis.

## Acknowledgements

The authors express their sincere appreciation to the Surrey Institute for People-Centred Artificial Intelligence (PAI), the Global Centre for Clean Air Research (GCARE), and Surrey Research Computing (SRC) at the University of Surrey, United Kingdom, for providing valuable support, computational resources, and technical assistance for this work. We also thank the National Council for Scientific and Technological Development (CNPq, Brazil) for their support, as Erick G. Sperandio Nascimento is a CNPq technological development fellow (Proc. 313527/2026-1). PK acknowledges the support received through the RECLAIM Network Plus (EP/W034034/1), GP4Streets (UKRI281), GreenCities (NE/X002799/1), GREENIN Micro Network Plus (UKRI1239), and UGPN-funded GREENICON projects. Alex Santos acknowledges the support of the Research Support Foundation of the State of Bahia (FAPESB) through the INCITE CCUS project.

## References

1. Hydrogen UK. Electrolytic Hydrogen Production. Hydrogen UK, September 2023. Available at: https://hydrogen-uk.org/wp-content/uploads/2023/09/HUK-Electrolytic-Hydrogen-Production-Report.pdf
2. Department for Business, Energy & Industrial Strategy (BEIS), 2021. Hydrogen Production Costs 2021. UK Government, Available at: https://www.gov.uk/government/publications/hydrogen-production-costs-2021
3. Mohammad Abdul Baseer, Harjeet Singh, Prashant Kumar, Erick Giovani Sperandio Nascimento, AI-driven surrogate modelling for simulating hydrogen production via proton exchange membrane water electrolysers, International Journal of Hydrogen Energy, Volume 127, 2025, Pages 462-483, ISSN 0360-3199, https://doi.org/10.1016/j.ijhydene.2025.04.098.
4. Wang, T., Cao, X. & Jiao, L. PEM water electrolysis for hydrogen production: fundamentals, advances, and prospects. Carb Neutrality 1, 21 (2022). https://doi.org/10.1007/s43979-022-00022-8
5. V.A. Martinez Lopez, H. Ziar, J.W. Haverkort, M. Zeman, O. Isabella, Dynamic operation of water electrolyzers: A review for applications in photovoltaic systems integration, Renewable

and Sustainable Energy Reviews, Volume 182, 2023, 113407, ISSN 1364-0321, https://doi.org/10.1016/j.rser.2023.113407.

6. Alexander Buttler, Hartmut Spliethoff, Current status of water electrolysis for energy storage, grid balancing and sector coupling via power-to-gas and power-to-liquids: A review, Renewable and Sustainable Energy Reviews, Volume 82, Part 3, 2018, Pages 2440-2454, ISSN 1364-0321, https://doi.org/10.1016/j.rser.2017.09.003.
7. S. Shiva Kumar, Hankwon Lim; Recent advances in hydrogen production through proton exchange membrane water electrolysis a review. Sustainable Energy Fuels 2023; 7 (15): 3560–3583. https://doi.org/10.1039/d3se00336a
8. Safiye Nur Ozdemir, Oguzhan Pektezel, Performance prediction of experimental PEM electrolyzer using machine learning algorithms, Fuel, Volume 378, 2024, 132853, ISSN 0016-2361, https://doi.org/10.1016/j.fuel.2024.132853.
9. Ibrahim Shomope, Amani Al-Othman, Muhammad Tawalbeh, Hussam Alshraideh, Fares Almomani, Machine learning in PEM water electrolysis: A study of hydrogen production and operating parameters, Computers & Chemical Engineering, Volume 194, 2025, 108954, ISSN 0098-1354, https://doi.org/10.1016/j.compchemeng.2024.108954.
10. Ali Hayatzadeh, Moslem Fattahi, Ashkan Rezaveisi, Machine learning algorithms for operating parameters predictions in proton exchange membrane water electrolyzers: Anode side catalyst, International Journal of Hydrogen Energy, Volume 56, 2024, Pages 302-314, ISSN 0360-3199, https://doi.org/10.1016/j.ijhydene.2023.12.149.
11. M. Raissi, P. Perdikaris, G.E. Karniadakis, Physics-informed neural networks: A deep learning framework for solving forward and inverse problems involving nonlinear partial differential equations, Journal of Computational Physics, Volume 378, 2019, Pages 686-707, ISSN 0021-9991, https://doi.org/10.1016/j.jcp.2018.10.045.
12. Karniadakis, G.E., Kevrekidis, I.G., Lu, L. *et al.* Physics-informed machine learning. Nat Rev Phys 3, 422–440 (2021). https://doi.org/10.1038/s42254-021-00314-5
13. Seyed Masoud Parsa, Physics-informed machine learning meets renewable energy systems: A review of advances, challenges, guidelines, and future outlooks, Applied Energy, Volume 402, Part A, 2025, 126925, ISSN 0306-2619, https://doi.org/10.1016/j.apenergy.2025.126925.
14. Yan, J., Jiao, L. & Chen, Z. Transfer learning enhanced deep neural network surrogate model for rapid multiphysics simulation of alkaline water electrolyzers. Sci Rep 16, 13680 (2026). https://doi.org/10.1038/s41598-026-43905-x.
15. Yong-Woon Kim, Jihyeok Lee, Chulung Kang, Yung-Cheol Byun, Hard-constraint physics-residual networks for hydrogen crossover prediction and high-pressure extrapolation in PEM water electrolysis, Applied Energy, Volume 421, 2026, 128220, ISSN 0306-2619, https://doi.org/10.1016/j.apenergy.2026.128220.
16. Lu, Y.; Ji, H.; Sun, J.; Huang, T.; Yuan, F.; Yang, F. Current-Step-Based Fast Electrochemical Parameter Identification for PEMWE Using a Physics-Informed Neural Network. *Energies* 2026, *19*, 3963. https://doi.org/10.3390/en19173963.
17. Mohamed, A., Ibrahem, H., & Kim, K. (2022). Machine learning-based simulation for proton exchange membrane electrolyzer cell. Energy Reports, 8, 13425-13437. https://doi.org/10.1016/j.egyr.2022.09.135.
18. Yang, Rui., Mohamed, A., & Kim, K. (2023). Optimal design and flow-field pattern selection of proton exchange membrane electrolyzers using artificial intelligence. Energy, 264, 126135. https://doi.org/10.1016/j.energy.2022.126135.
19. Yodwong, B.; Guilbert, D.; Phattanasak, M.; Kaewmanee, W.; Hinaje, M.; Vitale, G. Faraday’s Efficiency Modeling of a Proton Exchange Membrane Electrolyzer Based on Experimental Data. Energies 2020, *13*, 4792. https://doi.org/10.3390/en13184792
20. Ángel Hernández-Gómez, Victor Ramirez, Damien Guilbert, Investigation of PEM electrolyzer modeling: Electrical domain, efficiency, and specific energy consumption, International Journal of Hydrogen Energy, Volume 45, Issue 29, 2020, Pages 14625-14639, ISSN 0360-3199, https://doi.org/10.1016/j.ijhydene.2020.03.195.
21. Lauri Järvinen, Pietari Puranen, Antti Kosonen, Vesa Ruuskanen, Jero Ahola, Pertti Kauranen, Michael Hehemann, Automized parametrization of PEM and alkaline water electrolyzer polarisation curves, International Journal of Hydrogen Energy, Volume 47, Issue 75, 2022, Pages 31985-32003, ISSN 0360-3199, https://doi.org/10.1016/j.ijhydene.2022.07.085.

22. Abedin, T., Xu, H. & Uddin, S. The impact of *K* selection in *K*-fold cross-validation on bias and variance in supervised learning models. Sci Rep 16, 6084 (2026). https://doi.org/10.1038/s41598-026-37247-x.

23. Souza, R. R., Toebe, M., Mello, A. C., & Bittencourt, K. C. (2023). Sample size and Shapiro-Wilk test: An analysis for soybean grain yield. European Journal of Agronomy, 142, 126666. https://doi.org/10.1016/j.eja.2022.126666.

24. Chicco, D., Sichenze, A. & Jurman, G. A simple guide to the use of Student’s *t*-test, Mann-Whitney U test, Chi-squared test, and Kruskal-Wallis test in biostatistics. BioData Mining 18, 56 (2025). https://doi.org/10.1186/s13040-025-00465-6.

25. Galvão, S. L. J., Matos, J. C. O., Kitagawa, Y. K. L., Conterato, F. S., Moreira, D. M., Kumar, P., & Nascimento, E. G. S. (2022). Particulate matter forecasting using different deep neural network topologies and wavelets for feature augmentation. Atmosphere, 13, 1451. https://doi.org/10.3390/atmos13091451.

26. Derwent, R. G. (2023). Global warming potential (GWP) for hydrogen: Sensitivities, uncertainties and meta-analysis. International Journal of Hydrogen Energy, 48(22), 8328–8341. https://doi.org/10.1016/j.ijhydene.2022.11.219.

27. Chandrashekar SV, Khan F, Sridhar S, Dhanaraj RK, Balusamy B, Pamucar D, Sathyamoorthy M. A hybrid physics-informed neural and explainable AI approach for scalable and interpretable AQI predictions. MethodsX. 2025 Aug 29; 15: 103597. https://doi.org/10.1016/j.mex.2025.103597.

28. Syed Shehryar Ali Naqvi, Muhammad Faseeh, Murad Ali Khan, Qazi Waqas Khan, Do-Hyeun Kim, Accurate hydrogen flow prediction in proton exchange membrane electrolyzers using feature selection and stacked ensemble learning, Energy Reports, Volume 16, 2026, 109403, ISSN 2352-4847, https://doi.org/10.1016/j.egyr.2026.109403.